\documentclass[letterpaper]{article} 
\usepackage[preprint]{aaai2027}  
\usepackage[hyphens]{url}  
\usepackage{graphicx} 
\usepackage{natbib}  
\usepackage{caption} 
\usepackage{algorithm}
\usepackage{array}
\usepackage{amsmath} 
\usepackage{booktabs}
\usepackage{amsthm} 
\newtheorem{theorem}{Theorem} 
\usepackage{enumitem}

\newenvironment{conditionlist}[1]
  {\begin{enumerate}[
    label=(#1\arabic*),
    ref=#1\arabic*,
    leftmargin=*
  ]}
  {\end{enumerate}}

\newtheorem{lemma}{Lemma}

\newtheorem*{claim}{Claim}
\usepackage{amssymb}  
\usepackage{algpseudocode} 
\usepackage{siunitx}
\usepackage{newfloat}
\usepackage{listings}
\DeclareCaptionStyle{ruled}{labelfont=normalfont,labelsep=colon,strut=off} 
\floatstyle{ruled}
\newfloat{listing}{tb}{lst}{}
\floatname{listing}{Listing}

\usepackage{booktabs}

\title{Trajectory-Cost Optimization for Multi-Stage LLM Routing with Finite-Sample Deployment Guarantees}
\author{
    Xueyang Li\textsuperscript{\rm 1},
    Naihao Xu\textsuperscript{\rm 1},
    Gelei Xu\textsuperscript{\rm 1},
    Ching-Hao Chiu\textsuperscript{\rm 1},\\
    Kun Huang\textsuperscript{\rm 2},
    Danny Z. Chen\textsuperscript{\rm 1},
    Yiyu Shi\textsuperscript{\rm 1}
}

\affiliations{
    \textsuperscript{\rm 1}University of Notre Dame, Notre Dame, IN, USA\\
    \textsuperscript{\rm 2}Indiana University School of Medicine, Indianapolis, IN, USA
}

\begin{document}

\maketitle

\begin{abstract} Multi-stage LLM routing reduces serving cost by deciding after each model call whether to commit the current answer, continue to another model, or defer to a human. Existing cost-aware routers lack finite-sample deployment guarantees, whereas risk-control methods certify prespecified policy families and typically treat cost only post hoc. Consequently, they may spend expensive model calls on queries unlikely to benefit from escalation and cannot directly minimize cost under explicit deployment constraints. To address this gap, we introduce Boundary-Adaptive Bellman Routing (BABR), a certified constrained-control framework for minimizing expected trajectory cost over finite acyclic model graphs under joint selective-risk and minimum-automation-coverage constraints. Its central principle is that routing should depend not only on the current-answer risk, but also on whether any legal continuation is worth its trajectory cost. BABR turns this principle into certified trajectory-level control: using action costs and downstream continuation values, it determines when to commit, which legal successor to invoke, and when to defer, while providing independent finite-sample certification of the selected policy for selective risk and minimum automation coverage. We further establish theoretical guarantees for policy structure, within-class population cost near-optimality, and joint finite-sample deployment validity. To the best of our knowledge, BABR is the first framework to combine post-call trajectory-cost optimization with finite-sample guarantees on both constraints. Across all evaluated settings, BABR outperforms strong topology-matched baselines in paired trajectory cost while preserving a certified operating region comparable to, and often larger than, those of the baselines.
\end{abstract}
\begin{links}
    \link{Code}{https://github.com/XLIAaron/BABR}
\end{links}

\section{Introduction}

Large language models (LLMs) are deployed across consumer, enterprise, and professional applications. But, available models differ markedly in capability, latency, and cost. Cascaded inference exploits this heterogeneity by starting at a cheaper model and escalating only when additional computation is worthwhile~\cite{fanconi2026cascaded}. This formulation turns LLM serving into a sequential resource-allocation problem. After each model call, the router observes the current output and chooses whether to commit the current answer, continue to another model, or defer to a human. The relevant cost measure is hence not the cost of any single model invocation but the cumulative trajectory cost incurred before the system produces a final automated response or defers the query to a human reviewer. However, trajectory cost minimization alone permits unsafe early commitments, whereas imposing merely a reliability constraint allows the risk target to be satisfied through excessive human deferral, shifting rather than reducing the operational burden. Hence, we aim to minimize the expected trajectory cost subject to an upper bound on selective risk and a lower bound on automation coverage.

\begin{figure}[t]
\centering
\includegraphics[width=\columnwidth]{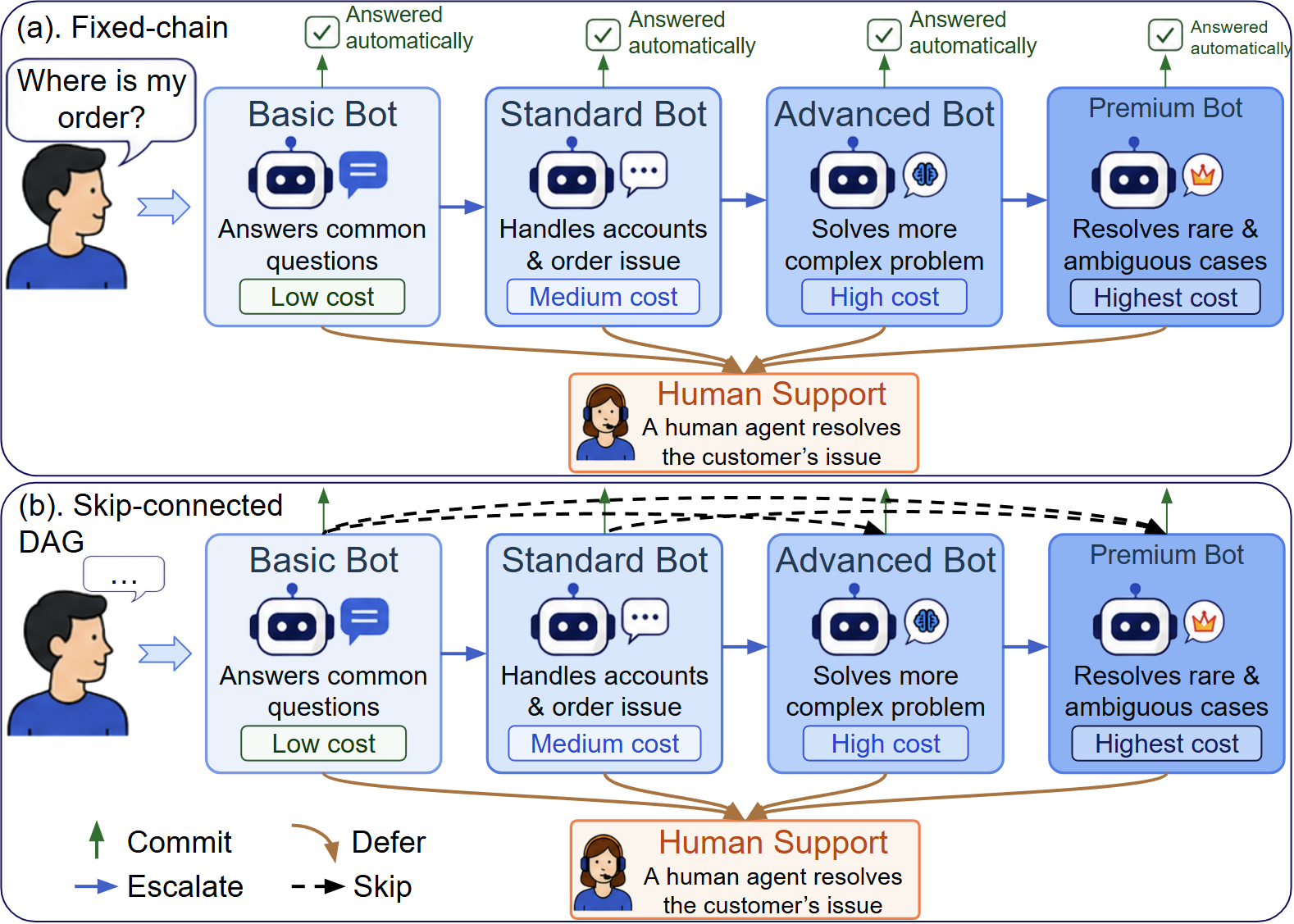}
\caption{Post-call routing over (a) a fixed chain and (b) a
skip-connected DAG. After each model call, the router may commit,
invoke a legal successor, or defer to a human.}
\label{fig:topologies}
\end{figure}

We study this finite-horizon, multi-stage routing problem over a directed acyclic model graph (DAG). Within this graph family, a fixed chain~\cite{chen2023frugalgpt} requires every escalated query to follow the same predetermined sequence of increasingly capable models until reaching a terminal model or a human reviewer (Fig.~\ref{fig:topologies}(a)). However, this call sequence can incur unnecessary intermediate costs when the current output indicates that some downstream models are unlikely to resolve the query. In the more general skip-connected setting (Fig.~\ref{fig:topologies}(b)), the router may bypass models and route directly to a successor with the most favorable expected cost--capability trade-off. The fixed chain is the strict directed-path special case; both topologies share the same constrained deployment objective and differ only in their legal continuation actions.

Under either topology, trajectory cost, selective risk, and automation coverage are coupled through the routing trajectory: each action changes both immediate cost and downstream opportunities. Consequently, equally uncertain queries may warrant different actions depending on their expected benefit from escalation, while local decisions must collectively satisfy population-level constraints from finite data. Existing methods address only parts of this objective. Finite-sample risk-control approaches certify prespecified accept/reject or configuration families but do not generate continuation-aware, cost-sensitive trajectories~\cite{angelopoulos2024conformal,angelopoulos2025learn, laufer2022efficiently,wang2026coin}. Cost-aware cascades and routers optimize model use but generally lack simultaneous finite-sample guarantees on selective risk and minimum automation coverage, and often assume one-shot or fixed-order routing~\cite{chen2023frugalgpt,aggarwal2024automix, chen2024routerdc,feng2025graphrouter,fanconi2026cascaded}. CCPO~\cite{si2026conformal} targets repeated base--guide orchestration and answer-set coverage rather than a single routing trajectory under these two deployment constraints. Thus, post-call trajectory-cost minimization with finite-sample guarantees on both constraints remains unresolved across fixed-chain and multi-successor routing settings.

To address this gap, we introduce \textbf{Boundary-Adaptive Bellman Routing} (BABR), a certified constrained-control framework for minimizing expected trajectory cost in multi-stage LLM routing under explicit selective-risk and minimum-automation constraints. Its central premise is simple: \textbf{a routing decision should depend not only on the risk of the current answer, but also on whether any possible continuation is worth its trajectory cost.} Our contributions are fourfold. (i) A unified constrained formulation for fixed-chain and skip-connected-DAG routing. (ii) Continuation-aware dual Bellman control that incorporates immediate action costs and downstream continuation values directly into routing decisions. (iii) Boundary-adaptive finite policy generation, exact empirical minimum-cost selection among certificate-aware admissible policies, and independent one-shot certification. (iv) Theoretical guarantees for structured action regions, within-class population cost near-optimality, and joint finite-sample validity. To the best of our knowledge, BABR is the first framework to combine post-call trajectory-cost optimization over fixed DAG model graphs with finite-sample guarantees on both deployment constraints. Across MMLU~\cite{hendrycks2020measuring} and HotpotQA~\cite{yang2018hotpotqa}, it reduces paired trajectory cost by $7.7$--$78.6\%$ in every evaluated aggregate comparison with strong topology-matched baselines while maintaining a comparable or larger certified operating region.

\section{Related Work}

\paragraph{Cost-aware LLM routing and cascades.} Prior work reduces LLM inference cost through both one-shot model selection and sequential cascading. Portfolio routers such as RouterDC~\cite{chen2024routerdc}, GraphRouter~\cite{feng2025graphrouter}, and RouteLLM~\cite{ong2024routellm} select a model for each query before observing any candidate output, whereas cascade-based methods such as FrugalGPT~\cite{chen2023frugalgpt} and AutoMix~\cite{aggarwal2024automix} permit sequential escalation based on intermediate confidence or verification signals. Human-aware cascades additionally include abstention or expert referral~\cite{fanconi2026cascaded}. Most of these methods optimize an empirical or soft quality-cost trade-off, and many assume either a fixed escalation sequence or a one-shot model choice. Reliable Edge--Cloud--Expert Cascades~\cite{hou2026reliable} is a finite-sample fixed-chain method close to our approach, but its all-query misalignment metric can decrease with additional expert referral. Instead, we constrain error conditioned on automation and separately on lower-bound automation. 


\paragraph{Selective prediction and finite-sample risk control.} Selective prediction augments a predictor with a reject option and
studies the resulting risk--coverage trade-off~\cite{el2010foundations,geifman2019selectivenet}. Finite-sample risk-control methods such as CRC~\cite{angelopoulos2024conformal}, RCPS~\cite{bates2021distribution}, LTT~\cite{angelopoulos2025learn}, and Pareto Testing~\cite{laufer2022efficiently} provide statistically valid selections over threshold or configuration families. The recent COIN framework~\cite{wang2026coin} calibrates a single-answer uncertainty threshold, while Fast yet Safe~\citep{jazbec2024fast} controls prespecified neural-network early exits. However, these methods neither decide which downstream models to invoke nor incorporate cumulative trajectory cost into multistage policy generation.

\paragraph{Constrained sequential decision making.} Classical constrained MDPs and constrained-RL methods, including CPO~\cite{achiam2017constrained} and RCPO~\cite{tessler2018reward}, optimize sequential policies under expectation constraints~\cite{altman2021constrained}. RCPO uses multi-timescale actor--critic updates and provides asymptotic feasibility under its assumptions. 
BABR shares RCPO's Lagrangian foundation but differs in its policy class, solution method, and guarantees.
CCPO~\cite{si2026conformal} 
combines constrained reinforcement learning with conformal reliability for repeated base-guide orchestration, but its native output is an answer set with set-coverage semantics. BABR instead deploys a deterministic policy producing one routing path per query, and controls conditional single-answer error and minimum automation. Faithful adaptations of such methods would require designing a new router for RCPO or changing CCPO's output object, so we treat them as methodologically related methods rather than direct baselines. Relatedly, learning-to-defer methods primarily study single-stage model--human assignment rather than cumulative multi-model trajectories~\cite{madras2018predict,pmlr-v119-mozannar20b, mozannar2023should}.




\section{Methodology}
\label{sec:method}

\subsection{Problem Formulation}
\label{sec:problem}
\paragraph{Routing graph, path legality, and outcomes.}
Let $(X,Y)\sim\mathcal P$, where $\mathcal P$ is the deployment
distribution over queries $X$ and ground-truth answers $Y$. The model portfolio is a finite DAG
$\mathcal G=(\mathcal V,\mathcal E)$, with every query starting from
the designated initial model $v_0 \in \mathcal V$. Here, $\mathcal V$ is the set of
automated models, and an edge $(v,j)\in\mathcal E$ permits invoking
model $j$ after observing the output of model $v$. Invoking model $v$ incurs cost $c_v\geq0$ and produces an observable output with proposed answer $\widehat Y_v(X)$. At
stage $t$, let $v_t$ denote the model just invoked and $S_t$ denote the
resulting post-call state comprising the query, the ordered sequence
of invoked models and their observed outputs through $v_t$, and all
preceding routing actions. A fixed chain is the directed-path special
case of $\mathcal G$.

Let
$\operatorname{Succ}(v):=\{j\in\mathcal V:(v,j)\in\mathcal E\}$ denote the legal successors of $v$.
The available actions at $S_t$ are
$\mathcal A(S_t):=
\{\mathrm{Commit},\mathrm{Defer}\}
\cup
\{\mathrm{Invoke}(j):j\in\operatorname{Succ}(v_t)\}$.
Commit returns $\widehat Y_{v_t}(X)$ at no additional model-call cost;
$\mathrm{Invoke}(j)$ incurs cost $c_j$, invokes model $j$, and produces the
next post-call state; Defer transfers the query to a human at cost
$h\geq0$. If $\operatorname{Succ}(v_t)=\varnothing$, only Commit and
Defer remain. A deterministic routing policy $\pi$ maps each reachable
post-call state to an available action,
$\pi(S_t)\in\mathcal A(S_t)$. It is \emph{path legal} if its decision
uses only information recorded in $S_t$; ground-truth labels and
outputs of uncalled models may be used as offline supervision but not
as deployment-time features. 

Given input $X$ and policy $\pi$, let $v_0,\ldots,v_T$ denote the models invoked by $\pi$, where $T$ is the terminal decision index, i.e., the first stage at which the policy commits or defers. Since $\mathcal G$ is finite and acyclic, $T$ is finite. Let $\ell(\widehat y,y)\in\{0,1\}$ equal one when
$\widehat y$ is incorrect. Define
\begin{equation}
\begin{aligned}
A_\pi(X)
&:=\mathbf 1\{\pi(S_T)=\mathrm{Commit}\},\\
W_\pi(X,Y)
&:=A_\pi(X)\,
\ell\!\left(\widehat Y_{v_T}(X),Y\right),\\
C_\pi(X)
&:=\sum_{t=0}^{T}c_{v_t}
+h\,\mathbf 1\{\pi(S_T)=\mathrm{Defer}\}.
\end{aligned}
\label{eq:routing-outcomes}
\end{equation}
Here, $A_\pi$ denotes automated resolution, $W_\pi$ flags an incorrect
automated response, and $C_\pi$ is the trajectory cost. Deferred queries satisfy
$A_\pi=W_\pi=0$, and $A_\pi W_\pi=W_\pi$.

\paragraph{Constrained deployment objective.}
Using the outcomes above, let $\Pi$ be a class of deterministic
path-legal policies. All probabilities and expectations below are
taken under $\mathcal P$. Given a selective-risk target $\alpha\in(0,1)$ and
a minimum-automation target $\kappa\in(0,1]$, our population objective is
\begin{equation}
\begin{aligned}
\min_{\pi\in\Pi}\quad
& C(\pi):=\mathbb E[C_\pi(X)]\\
\text{subject to}\quad
& R_{\mathrm{sel}}(\pi):=
\Pr(W_\pi=1\mid A_\pi=1)\leq\alpha,\\
& \operatorname{Cov}(\pi):=
\Pr(A_\pi=1)=\mathbb E[A_\pi]\geq\kappa.
\end{aligned}
\label{eq:population-problem}
\end{equation}
The constraints rule out unsafe low-cost commitments and excessive
human deferral. $\kappa>0$ also makes the conditional risk well
defined. Since $A_\pi W_\pi=W_\pi$ and every feasible policy satisfies
$\mathbb E[A_\pi]>0$, we have
\[
R_{\mathrm{sel}}(\pi)
=
\frac{\mathbb E[A_\pi W_\pi]}{\mathbb E[A_\pi]}.
\]
Hence the constraints are exactly equivalent to
\begin{equation}
\begin{aligned}
g_r(\pi)
&:=\mathbb E[A_\pi(W_\pi-\alpha)]\leq0,\\
g_c(\pi)
&:=\kappa-\mathbb E[A_\pi]\leq0.
\end{aligned}
\label{eq:expectation-constraints}
\end{equation}

\begin{figure*}[t]
\centering
\includegraphics[width=0.87\textwidth]{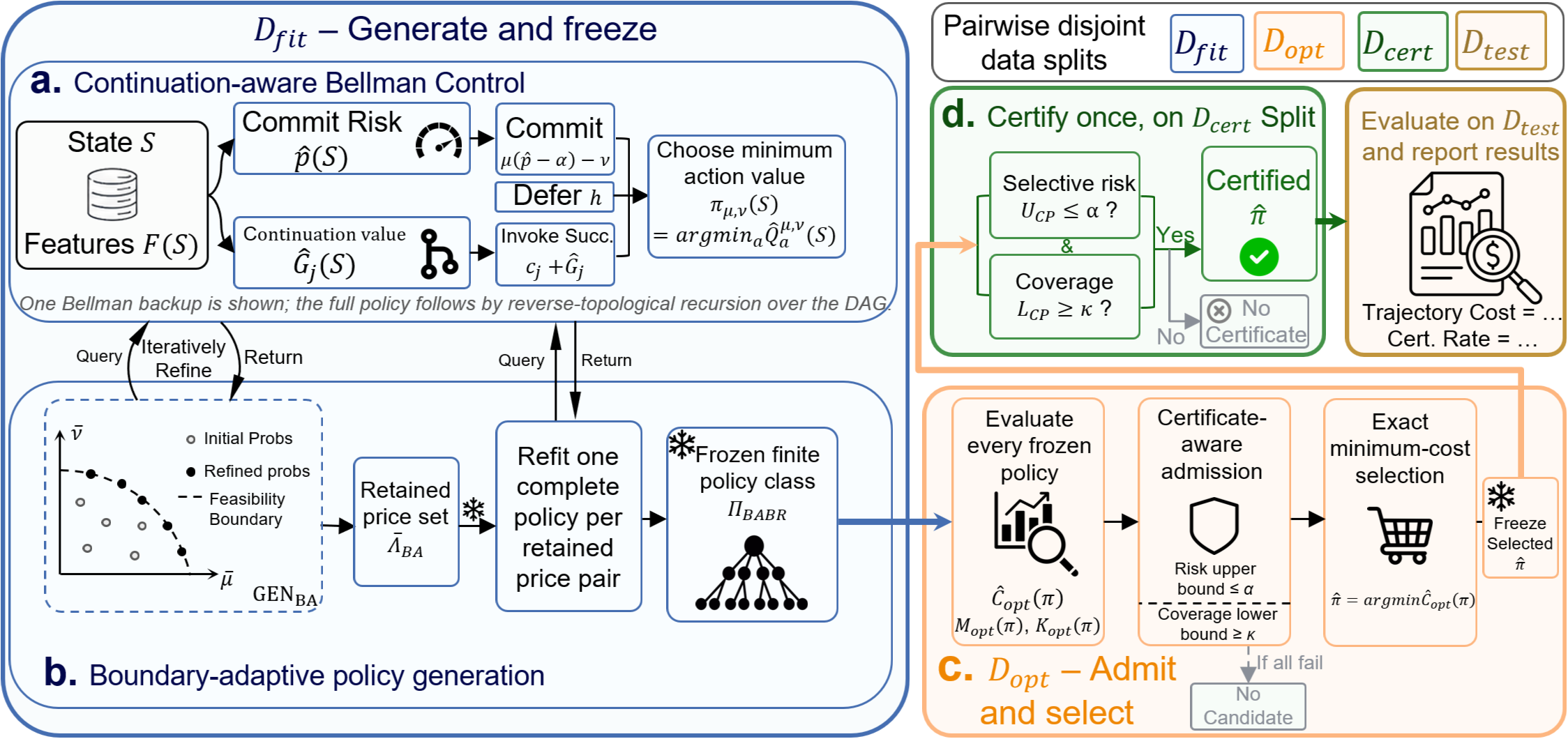}
\caption{Overview of the BABR architecture.}
\label{fig:babr-architecture}
\end{figure*}

\subsection{Boundary-Adaptive Bellman Routing (BABR)}
\label{sec:babr}


Fig.~\ref{fig:babr-architecture} summarizes BABR over four
pairwise-disjoint splits. Panels (a) and (b) use $D_{\mathrm{fit}}$ to
fit path-legal state models and freeze a finite deterministic policy
class; panel (c) uses $D_{\mathrm{opt}}$ for certificate-aware
admission and exact empirical minimum-cost selection; panel (d)
certifies the frozen selected policy once on $D_{\mathrm{cert}}$.
$D_{\mathrm{test}}$ is used only to evaluate and report results.

\paragraph{Continuation-aware Bellman control.}
Fig.~\ref{fig:babr-architecture}(a) illustrates one statewise
Bellman backup. Let $F(S)$ denote a feature representation of the path-legal
information recorded in post-call state $S$. For a post-call state $S$ associated with model $v$, BABR fits on
$D_{\mathrm{fit}}$ a calibrated commit-risk estimator
$
\widehat p(S)
\approx
\Pr\!\left(
\ell(\widehat Y_v(X),Y)=1
\mid F(S)
\right)
$.
Following classical constrained-control formulations
\cite{altman2021constrained}, we associate nonnegative shadow prices $\mu$ and $\nu$ with
$g_r$ and $g_c$, respectively. For fixed $(\mu,\nu)$, the population Lagrangian is
\begin{equation}
\begin{aligned}
\mathcal L(\pi;\mu,\nu)
&=
C(\pi)+\mu g_r(\pi)+\nu g_c(\pi)\\
&=
\nu\kappa+
\mathbb E\!\left[
C_\pi+
A_\pi\{\mu(W_\pi-\alpha)-\nu\}
\right].
\end{aligned}
\label{eq:babr-lagrangian}
\end{equation}
Here, $\mu$ prices automated error and $\nu$ rewards automated
resolution; the policy-independent constant $\nu\kappa$ does not
affect statewise action comparisons. After dropping this constant, the
remaining integrand defines the augmented trajectory cost decomposed
by the cost-form Bellman recursion below, in which smaller values are
preferred. 

Let $\widehat V^{\mu,\nu}(S)$ denote the minimum predicted augmented
cost-to-go from post-call state $S$. If invoking a legal successor
$j\in\operatorname{Succ}(v)$ leads to the next post-call state $S'$,
BABR fits an edge-specific continuation-value estimator
\[
\widehat G_j^{\mu,\nu}(S)
\approx
\mathbb E\!\left[
\widehat V^{\mu,\nu}(S')
\mid F(S),\mathrm{Invoke}(j)
\right].
\]
This \emph{continuation value} is the expected downstream augmented
cost-to-go from $S'$, excluding the immediate invocation cost $c_j$
but including all subsequent model calls, human deferral, and the
shadow-priced contribution of any eventual automated commit.

For $a\in\mathcal A(S)$, let $\widehat Q_a^{\mu,\nu}(S)$ denote the
\emph{cost-form Bellman action value}: the predicted augmented
cost-to-go from taking action $a$ at $S$ and then following the
Bellman-optimal continuation:
\begin{equation}
\widehat Q_a^{\mu,\nu}(S)
=
\begin{cases}
\mu\bigl(\widehat p(S)-\alpha\bigr)-\nu,
& a=\mathrm{Commit},\\
h,
& a=\mathrm{Defer},\\
c_j+\widehat G_j^{\mu,\nu}(S),
& a=\mathrm{Invoke}(j).
\end{cases}
\label{eq:babr-action-values}
\end{equation}
The fitted Bellman state value and induced policy are
$\widehat V^{\mu,\nu}(S)
=\min_{a\in\mathcal A(S)}\widehat Q_a^{\mu,\nu}(S)$ and
$\pi_{\mu,\nu}(S)\in
\arg\min_{a\in\mathcal A(S)}\widehat Q_a^{\mu,\nu}(S)$,
respectively. A fixed tie rule specified in the supplementary material makes the
policy unique.

Because $\mathcal G$ is finite and acyclic, BABR fits the recursion in
reverse topological order: successor-state values serve as targets for
the continuation regressors at each predecessor
~\cite{puterman2014markov}. Because these targets depend on
$(\mu,\nu)$, the regressors are refitted for each pair, yielding one
complete deterministic policy $\pi_{\mu,\nu}$.

\paragraph{Boundary-adaptive policy generation.}
Figure~\ref{fig:babr-architecture}(b) summarizes policy-class
generation. Rather than spread a finite candidate budget uniformly over the shadow-price plane, BABR fixes the coverage-price ladder and search budget but adapts risk-price probes to held-out certificate-relevant transitions.

Let $\delta\in(0,1)$ denote the total confidence-failure probability, and let $\lambda\geq0$ and $\rho\in[0,1)$ be fixed
admission-buffer parameters shared by boundary generation and
$D_{\mathrm{opt}}$ admission. Assume that at least one action cost is positive. To remove dependence on the units used to express cost, define the
\emph{characteristic cost scale}
$S_c:=\max\{h,\max_{v\in\mathcal V}c_v\}$ and normalized prices
$\bar\mu:=\mu\alpha/S_c$ and $\bar\nu:=\nu/S_c$; equivalently,
$\mu=S_c\bar\mu/\alpha$ and $\nu=S_c\bar\nu$. The boundary search and
subsequent refit define
\begin{equation}
\begin{aligned}
\overline\Lambda_{\mathrm{BA}}
&:=
\mathsf{Gen}_{\mathrm{BA}}
\bigl(
D_{\mathrm{fit}};
\mathcal G,\alpha,\kappa,\delta,\lambda,\rho,
\{c_v\}_{v\in\mathcal V},h
\bigr),\\
\Pi_{\mathrm{BABR}}
&:=
\left\{
\pi_{S_c\bar\mu/\alpha,\;S_c\bar\nu}:
(\bar\mu,\bar\nu)\in\overline\Lambda_{\mathrm{BA}}
\right\}.
\end{aligned}
\label{eq:babr-class}
\end{equation}
To construct $\overline\Lambda_{\mathrm{BA}}$, the generator $\mathsf{Gen}_{\mathrm{BA}}$ internally partitions $D_{\mathrm{fit}}$. At each prespecified $\bar\nu$ rung, it invokes the Bellman constructor in Fig.~\ref{fig:babr-architecture}(a) on the training portion for each proposed $\bar\mu$, then uses the provisional policies' held-out risk--coverage behavior to bracket and refine the certificate-relevant transition. These search-time policies are discarded; the generator returns only the retained price set $\overline\Lambda_{\mathrm{BA}}$. 

After freezing this set, BABR refits one complete, price-dependent Bellman policy per retained pair on all of $D_{\mathrm{fit}}$, yielding the frozen class $\Pi_{\mathrm{BABR}} \subseteq\{\pi_{\mu,\nu}:\mu,\nu\geq0\}$. Selection is exact within this class, not over the continuous shadow-price domain. Complete pseudocode for $\mathsf{Gen}_{\mathrm{BA}}$ and full-$D_{\mathrm{fit}}$ refitting appears in Algorithms~S1 and~S2 of the supplementary material.

\paragraph{Certificate-aware selection and independent certification.}
Fig.~\ref{fig:babr-architecture}(c) and Fig.~\ref{fig:babr-architecture}(d) summarize selection and
certification. For a dataset
$D=\{(X_i,Y_i)\}_{i=1}^{n_D}$ and policy $\pi$, let
$M_D(\pi):=\sum_i A_\pi(X_i)$ and
$K_D(\pi):=\sum_i W_\pi(X_i,Y_i)$ denote the automated and
incorrect-automated counts, respectively, and let
$\widehat C_D(\pi):=n_D^{-1}\sum_i C_\pi(X_i)$ denote empirical mean
trajectory cost. Subscripts $\mathrm{opt}$ and $\mathrm{cert}$ denote these quantities
on $D_{\mathrm{opt}}$ and $D_{\mathrm{cert}}$, respectively.

For each candidate with $M_{\mathrm{opt}}(\pi)>0$, a prespecified
$D_{\mathrm{opt}}$-only rule chooses
$\delta_r(\pi),\delta_c(\pi)\geq0$ with
$\delta_r(\pi)+\delta_c(\pi)=\delta$ and computes one-sided
Clopper--Pearson upper bounds $U_{\mathrm{opt}}(\pi)$ for selective risk and lower bounds
$L_{\mathrm{opt}}(\pi)$ for automation coverage
\citep{clopper1934use}. $\delta_r(\pi)$ and $\delta_c(\pi)$ are the failure probabilities
assigned to the risk upper bound and coverage lower bound,
respectively. The selected policy's allocation is frozen before
$D_{\mathrm{cert}}$ is opened; the exact allocation rule is provided
in the \emph{Confidence-Budget Allocation} section of the
supplementary material.

For $M_{\mathrm{opt}}(\pi)>0$, define
\[
w_r(\pi)
:=
U_{\mathrm{opt}}(\pi)
-
\frac{K_{\mathrm{opt}}(\pi)}
     {M_{\mathrm{opt}}(\pi)}.
\]
Candidates with $M_{\mathrm{opt}}(\pi)=0$ are excluded. BABR selects
\begin{equation}
\begin{aligned}
\widehat\pi
\in
\arg\min_{\pi\in\Pi_{\mathrm{BABR}}}\quad
&\widehat C_{\mathrm{opt}}(\pi)\\[-1mm]
\text{subject to}\quad
&U_{\mathrm{opt}}(\pi)
+\min\{\lambda w_r(\pi),\rho\alpha\}
\leq\alpha,\\
&L_{\mathrm{opt}}(\pi)\geq\kappa.
\end{aligned}
\label{eq:babr-selection}
\end{equation}
Here, $\lambda$ scales the candidate-specific uncertainty margin and
$\rho$ caps it as a fraction of the user's risk budget; the added term
is the \emph{certificate-aware admission buffer}.
Equation~\eqref{eq:babr-selection} exactly minimizes empirical
trajectory cost over the admitted members of the frozen class, with exact cost ties resolved by the lexicographically smallest
normalized price pair $(\bar\mu,\bar\nu)$. If no policy is
admitted, BABR returns \textsc{No Candidate}. The admission buffer is
a selection mechanism intended to reduce selection optimism, not the
final deployment certificate.

After selection, BABR freezes $\widehat\pi$, all fitted components,
and its selected confidence allocation
$(\widehat\delta_r,\widehat\delta_c)$, and evaluates this single policy
once on $D_{\mathrm{cert}}$. Let
$M_{\mathrm{cert}}
:=M_{D_{\mathrm{cert}}}(\widehat\pi)$ and
$K_{\mathrm{cert}}
:=K_{D_{\mathrm{cert}}}(\widehat\pi)$.
If $M_{\mathrm{cert}}=0$, BABR returns
\textsc{No Certificate}; otherwise, the policy is certified only if
\begin{equation}
\begin{aligned}
U_{\mathrm{CP}}
(K_{\mathrm{cert}},M_{\mathrm{cert}};\widehat\delta_r)
&\leq\alpha,\\
L_{\mathrm{CP}}
(M_{\mathrm{cert}},n_{\mathrm{cert}};\widehat\delta_c)
&\geq\kappa.
\end{aligned}
\label{eq:final-certificate}
\end{equation}
If either inequality fails, BABR returns
\textsc{No Certificate}. After observing
$D_{\mathrm{cert}}$, neither the selected policy nor a fallback may be
modified and retested on the same sample without a fresh certification
set or an explicit multiplicity correction. 

\section{Theoretical Guarantees}
\label{sec:theory}

The preceding section specifies BABR's policy construction, optimization-split selection, and independent certification. We now state corresponding results for policy structure, population cost, and finite-sample validity. Full assumptions and proofs appear in the supplementary material section \emph{Proofs of the Theoretical Guarantees}. The certification result requires neither the structural assumptions nor correctly specified risk and continuation models.

\paragraph{Structured Bellman action regions.}
Fix a shadow-price pair $(\mu,\nu)$ and a nonterminal post-call
vertex. Let $p$ denote the current commit-risk coordinate, and let $B$
be a scalar coordinate measuring the benefit of the best legal
continuation. Define
\(
\widehat Q_{\mathrm{cont}}
:=
\min_{j\in\operatorname{Succ}(v)}
\widehat Q_{\mathrm{Invoke}(j)}
\),
with ties among minimizing successors resolved by the fixed rule. Assume that
$\widehat Q_{\mathrm{Commit}}
-\min\{\widehat Q_{\mathrm{Defer}},\widehat Q_{\mathrm{cont}}\}$
is nondecreasing in $p$ for fixed $B$, and that
$\widehat Q_{\mathrm{Defer}}-\widehat Q_{\mathrm{cont}}$
is nondecreasing in $B$ for fixed $p$.

\begin{theorem}[Structured action regions]
\label{thm:structure}
Under the preceding single-crossing conditions and BABR's fixed
deterministic tie rule, the Bellman policy admits a possibly degenerate
commit--continue--defer partition: there exist thresholds $\tau_{\mathrm{comm}}(B)$
and $\tau_{\mathrm{cont}}(p)$ such that it commits for $p\leq\tau_{\mathrm{comm}}(B)$, continues
through a Bellman-minimizing legal successor for
$p>\tau_{\mathrm{comm}}(B)$ and
$B\geq\tau_{\mathrm{cont}}(p)$, and defers otherwise. At a terminal vertex,
continuation is unavailable and the policy reduces to a
commit--defer threshold.
\end{theorem}

Thus, BABR commits at sufficiently low risk, continues only when the
best successor is sufficiently valuable, and defers otherwise. The theorem characterizes the shape of the
fitted policy and is not a finite-sample safety guarantee.

\paragraph{Population cost near-optimality.}
Condition on $D_{\mathrm{fit}}$, so that
$\Pi_{\mathrm{BABR}}$ is a fixed finite class of size
$N:=|\Pi_{\mathrm{BABR}}|$. Assume that $D_{\mathrm{opt}}$ consists
of $n_{\mathrm{opt}}$ independent deployment draws and is independent
of $D_{\mathrm{fit}}$, and that
$0\leq C_\pi(X)\leq C_{\max}$ for every
$\pi\in\Pi_{\mathrm{BABR}}$. For $\eta\in(0,1)$, let
$\Pi_{\mathrm{BABR}}^{\mathrm{rob}}(\eta)
\subseteq\Pi_{\mathrm{BABR}}$
be the explicit population-margin subclass defined in the
supplementary material. Lemma~S2 shows that all its members are
simultaneously admitted on $D_{\mathrm{opt}}$ with probability at
least $1-\eta/2$.

\begin{theorem}[Within-class population cost near-optimality]
\label{thm:cost}
If $\Pi_{\mathrm{BABR}}^{\mathrm{rob}}(\eta)\neq\varnothing$, then,
with probability at least $1-\eta$ over $D_{\mathrm{opt}}$, BABR
selects a candidate and
\begin{equation}
C(\widehat\pi)
\leq
\min_{\pi\in\Pi_{\mathrm{BABR}}^{\mathrm{rob}}(\eta)}
C(\pi)
+
2C_{\max}
\sqrt{
\frac{\log(4N/\eta)}
     {2n_{\mathrm{opt}}}
}.
\label{eq:cost-oracle}
\end{equation}
\end{theorem}

Thus, BABR exactly minimizes empirical cost over the admitted members of the
frozen class; the additive term in \eqref{eq:cost-oracle} reflects
finite-$D_{\mathrm{opt}}$ estimation of population cost. The result
does not control the representation gap to the continuous
shadow-price class or arbitrary routing policies.

\paragraph{Independent finite-sample certification.}
Let $\widehat\pi$ and
$(\widehat\delta_r,\widehat\delta_c)$ be frozen before
$D_{\mathrm{cert}}$ is observed, with
$\widehat\delta_r+\widehat\delta_c=\delta$.

\begin{theorem}[One-shot risk and coverage certification]
\label{thm:certificate}
Suppose that $D_{\mathrm{cert}}$ consists of independent deployment
draws and is independent of all policy construction and selection. If BABR returns
\textsc{Certified} only when \eqref{eq:final-certificate} holds, then
\begin{equation}
\Pr\!\left(
\textsc{Certified}
\;\land\;
\left[
R_{\mathrm{sel}}(\widehat\pi)>\alpha
\ \lor\
\operatorname{Cov}(\widehat\pi)<\kappa
\right]
\right)
\leq\delta.
\label{eq:joint-validity}
\end{equation}
\end{theorem}

Thus, the probability that BABR returns a certified but invalid policy
is at most $\delta$; the theorem does not guarantee that certification
succeeds.

\section{Experiments}

\paragraph{Experimental Setup.} We evaluate complementary multiple-choice and multi-hop QA regimes
using MMLU~\cite{hendrycks2020measuring} and
HotpotQA~\cite{yang2018hotpotqa}. MMLU uses 13,936 deduplicated questions; for HotpotQA, we uniformly sample 14,000 unfiltered examples from the training split and apply the official answer normalization. Correctness is defined by exact option-letter match on MMLU and normalized exact match on HotpotQA. Both routing topologies use the same frozen model inventory. The fixed
chain follows
Llama-3.2-3B $\rightarrow$ Qwen3-14B $\rightarrow$
Llama-3.3-70B $\rightarrow$ GPT-5.4, whereas the skip-connected DAG includes an edge from each model to every later model in this ordering~\cite{grattafiori2024llama,yang2025qwen3,openai2026gpt54}. Local models are 4-bit quantized on four NVIDIA A10 GPUs, with costs
measured in aggregate GPU-hours; GPT-5.4 token charges are converted
to the same A10-equivalent GPU-hour unit. Each query--model pair is
generated once and cached for all methods. After normalizing the 3B
call to unit cost, the per-call ledgers for
$(3\mathrm{B},14\mathrm{B},70\mathrm{B},\mathrm{GPT})$ are
$(1,4.8,25,36)$ on MMLU and $(1,4.3,15.7,78.7)$ on HotpotQA, while
human deferral incurs cost $h$. The primary ledger isolates model-call
and human-deferral costs; offline training and policy construction, as
well as router-side inference, are excluded uniformly across methods.

For each of 20 seeds, we randomly allocate $3{,}000$ examples each to $D_{\mathrm{fit}}$ and $D_{\mathrm{opt}}$, $6{,}000$ to $D_{\mathrm{cert}}$, and the remainder to $D_{\mathrm{test}}$. We sweep eight risk targets
$\alpha\in\{2,3,4,5,7.5,10,15,20\}\%$, three automation targets
$\kappa\in\{30,50,70\}\%$, and eight human-cost multipliers
$h/c_{\mathrm{GPT}}\in\{0.1,0.25,0.5,0.75,1,1.5,2,10\}$.
This yields 192 operating points and 3,840 seed-specific grid cells per
dataset--topology pair. We set $\delta=0.10$ and use
$(\lambda,\rho)=(2,0.2)$ throughout. For both datasets, commit risk is estimated by L2-regularized logistic
regression with five-fold cross-validation on $D_{\mathrm{fit}}$ and
isotonic calibration, while continuation values are estimated by
standardized Ridge regression. Both estimators use dataset-specific
path-legal features.
Boundary generation uses an internal 50/50 partition of
$D_{\mathrm{fit}}$, after which every retained Bellman policy is
refitted on the full fitting split. Additional implementation details are provided in the \emph{Model Outputs and Cost
Ledgers} and \emph{Implementation Details} sections of the
supplementary material.

\paragraph{Baselines and Evaluation Protocol.} We include two classes of comparators. First, simple but strong references test whether BABR's additional machinery is necessary: (i) a multistage confidence cascade adapted from selective prediction~\cite{jitkrittum2024doesconfidencebasedcascadedeferral}, (ii) a downstream-aware post-hoc deferral rule, and (iii) an Always-GPT reference. For the skip-connected DAG, we additionally include the best static path, selected from prespecified legal path templates with per-stage stop/defer thresholds under the common admission and certification protocol. Second, we evaluate topology-matched certified adaptations of strong published routing methods. The fixed-chain comparisons include AutoMix~\cite{aggarwal2024automix}, Cascaded Human--AI (CHA)~\cite{fanconi2026cascaded}, FrugalGPT~\cite{chen2023frugalgpt}, and Reliable Edge--Cloud--Expert routing (ECE)~\cite{hou2026reliable}. The skip-connected DAG comparisons include AutoMix and the one-shot portfolio routers RouterDC~\cite{chen2024routerdc}, GraphRouter~\cite{feng2025graphrouter}, and RouteLLM~\cite{ong2024routellm}. This topology-specific design avoids forcing a fixed-chain method into a DAG or treating a one-shot portfolio selector as a sequential cascade. 

We treat a published method as a direct baseline only if its native or minimally adapted form yields a single path-legal, cost-accountable trajectory over the same frozen model inventory and can be evaluated under our two constraints without changing its policy class or output semantics. For methods that do not natively guarantee both constraints, we preserve their $D_{\mathrm{fit}}$ policy-generation mechanisms and add only certificate-aware admission and minimum-cost selection on $D_{\mathrm{opt}}$, followed by one-shot certification on $D_{\mathrm{cert}}$. This common one-policy wrapper makes final-certificate validity independent of candidate-class size and ordering; family-wise LTT/Pareto alternatives could validate multiple candidates, but would make certification power depend on the candidate family and multiple-testing design ~\citep{angelopoulos2025learn,laufer2022efficiently}. Other method-specific architectures and hyperparameters follow the original papers or official implementations.

We report complementary fixed operating-point and across-grid
evaluations. The former fixes $(\mathcal G,\alpha,\kappa,h)$ and
evaluates trajectory cost and certification success over 20 split
seeds; the latter summarizes the complete locked grid to assess
robustness across deployment requirements. Grid cells are weighted
equally within each seed, and the seed is the unit of inference.
Certification rates use all cells, whereas cost comparisons use only
co-certified cells; relative differences are averaged first within
seed and then across seeds, and statistical significance is assessed using exact two-sided sign-flip tests on the resulting seed-level summaries.

\section{Results and Discussion}

\begin{figure}[t]
\centering
\includegraphics[width=1\columnwidth]{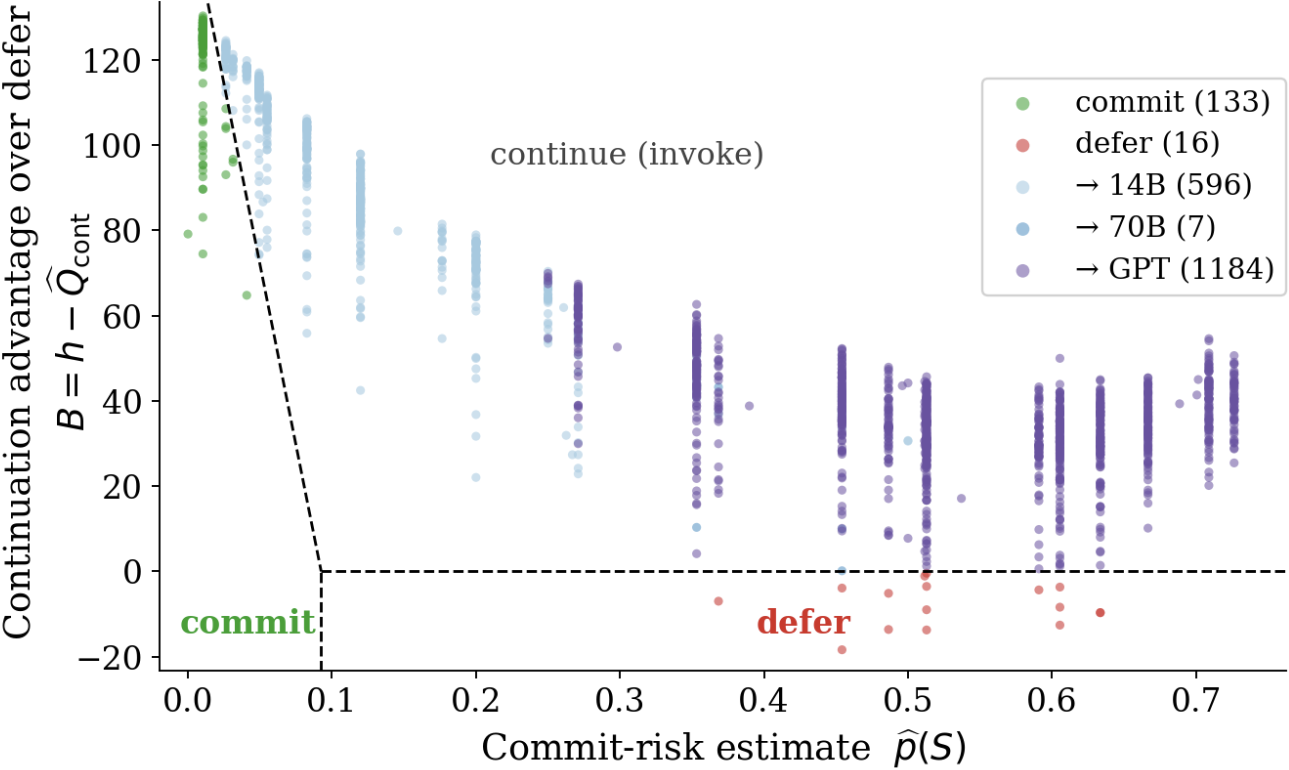}
\caption{
Realized action partition at the Llama-3.2-3B start state of a
certified skip-DAG BABR policy on held-out MMLU queries
($\alpha=0.05$, $\kappa=0.70$, $h=2c_{\mathrm{GPT}}$).
Dashed lines mark the fitted Bellman action-value boundaries.
}
\label{fig:action}
\end{figure}
\paragraph{Across-grid certified trajectory cost.}
Table~\ref{tab:macro-main} summarizes results across the full evaluation
grid. BABR consistently achieves lower paired trajectory cost in every
nonempty comparator--dataset--topology comparison, with aggregate
reductions ranging from $7.7\%$ to $78.6\%$ on co-certified cells.
On MMLU, BABR is $18.2$--$33.3\%$ cheaper than AutoMix, RouterDC, RouteLLM, and the best fixed path in the skip-connected DAG, and $7.7$--$33.8\%$ cheaper than CHA, AutoMix, and ECE in the fixed chain. On HotpotQA, it reduces cost by $35.7$--$78.6\%$ relative to the topology-matched state-of-the-art routing methods. Notably, BABR does not obtain these savings by materially shrinking the certified operating region. On MMLU, its certification rate exceeds that of 10 of the 15 comparator--topology pairs; in the remaining five comparisons, it trails by only $0.1$--$4.1$ percentage points. On HotpotQA, BABR attains the highest certification rate under both topologies ($24.7\%$). Taken together, these results indicate that BABR consistently shifts the certified cost--coverage frontier outward, delivering lower trajectory cost without sacrificing deployability.

HotpotQA has a substantially narrower certifiable region because the terminal model reaches only $82.8\%$ normalized exact match; with $\kappa=0.70$, no method certifies at $\alpha\leq0.10$. Because both topologies share the same outputs and terminal model, skip edges reduce cost but not the accuracy ceiling, yielding nearly identical certification rates. A counterfactual analysis that holds all HotpotQA model outputs fixed and varies only the cost ratio $c_{70\mathrm{B}}/c_{\mathrm{GPT}}$ is reported in the \emph{Cost-Ratio Counterfactual} section of the supplementary material.


\begin{figure}[t]
\centering
\includegraphics[width=\columnwidth]{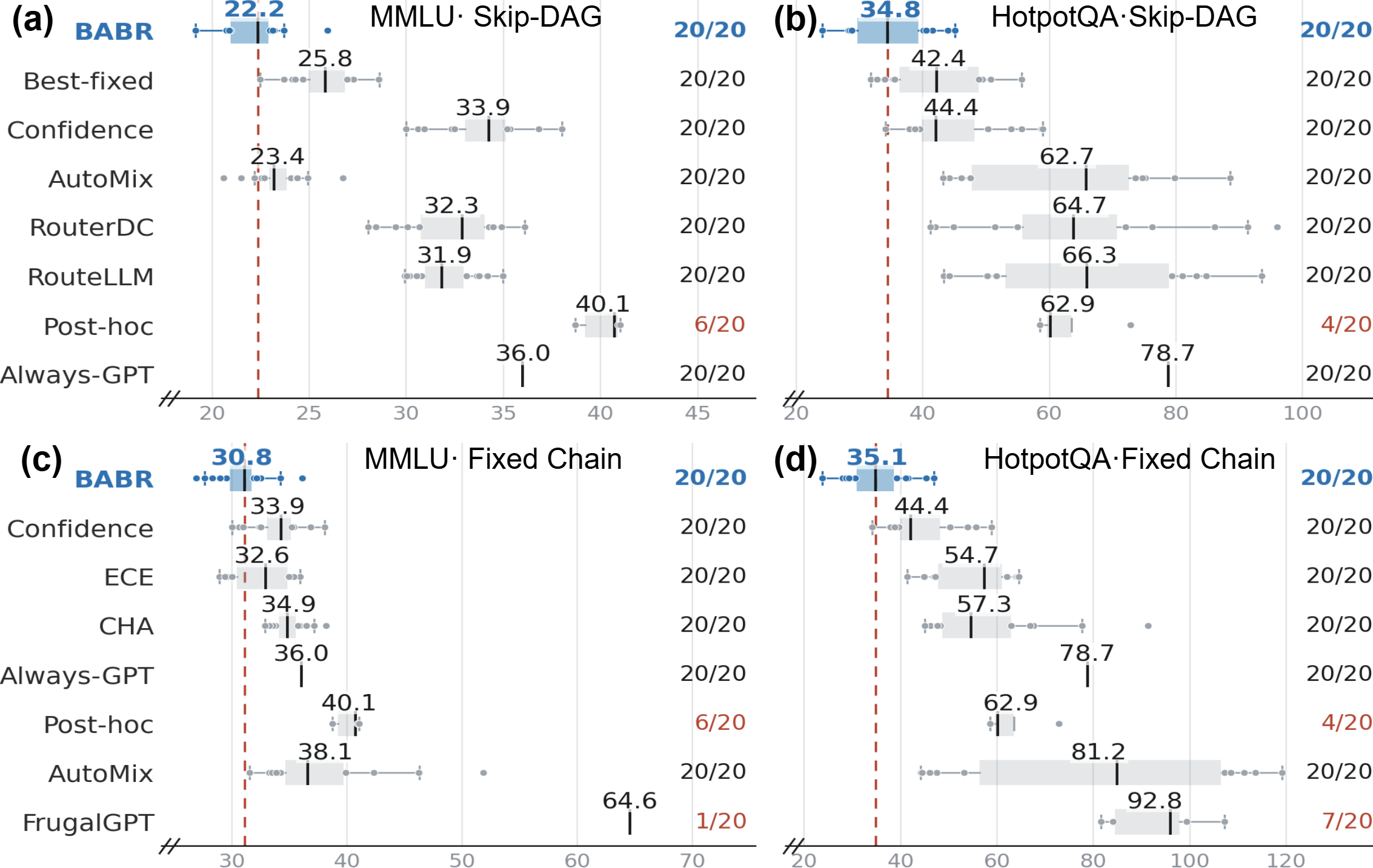}
\caption{
Certified trajectory cost at representative operating points
($\kappa=0.70$, $h=2c_{\mathrm{GPT}}$), with $\alpha=0.10$ for MMLU
and $\alpha=0.20$ for HotpotQA. Numbers above boxplots are mean costs,
black center lines mark medians, and right-hand labels give
certification counts out of 20 seeds.
}
\label{fig:micro}
\end{figure}

\paragraph{Performance at fixed operating points.}
As shown in Fig.~\ref{fig:micro}, at $\kappa=0.70$ and
$h=2c_{\mathrm{GPT}}$, with $\alpha=0.10$ for MMLU and
$\alpha=0.20$ for HotpotQA, BABR certifies in all $20$ seeds under
both routing topologies and attains the lowest mean certified
trajectory cost in every panel. In the skip-connected DAG, BABR costs
$22.2$ on MMLU and $34.8$ on HotpotQA, reducing cost by $5.1\%$
relative to AutoMix and $17.7\%$ relative to the best fixed path,
respectively, which are the next-lowest comparators that also certify
in all $20$ seeds. In the fixed chain, BABR costs $30.8$ and $35.1$,
improving by $5.2\%$ over ECE on MMLU and by $20.8\%$ over the
confidence cascade on HotpotQA. Since each cited comparator also certifies in all 20 seeds, the observed cost reductions cannot be attributed to differential certification. Relative to the fixed chain, skip connectivity reduces BABR's mean
trajectory cost from $30.8$ to $22.2$ on MMLU, but only from $35.1$
to $34.8$ on HotpotQA, consistent with the $c_{70B}/c_{\mathrm{GPT}}$ cost-ratio analysis above.


\paragraph{Realized Bellman action structure.}
Fig.~\ref{fig:action} visualizes the start-state decisions of a
frozen DAG policy on held-out MMLU queries. The empirical partition
follows the qualitative structure of
Theorem~\ref{thm:structure}: sufficiently low-risk states commit;
among the remaining states, positive continuation benefit leads to
another model call, whereas negative continuation benefit leads to
human deferral. The DAG further partitions the continuation region by
successor. Moderately risky continuation states are routed mainly to
Qwen3-14B, while the highest-risk states are sent predominantly directly to
GPT; Llama-3.3-70B is used only sparsely under this cost--capability ledger.
Thus, the fitted policy uses skip edges in a query-dependent manner and
learns both whether to continue and which legal successor is worth its
trajectory cost. 


\begin{table}[t]
\centering
{\small
\setlength{\tabcolsep}{2.6pt}
\renewcommand{\arraystretch}{1}
\begin{tabular}{@{}lSSSS@{}}
\toprule
& \multicolumn{2}{c}{MMLU}
& \multicolumn{2}{c}{HotpotQA} \\
\cmidrule(lr){2-3}\cmidrule(l){4-5}
Method
& \shortstack{$\Delta C$(\%)}
& \shortstack{Cert.(\%)}
& \shortstack{$\Delta C$(\%)}
& \shortstack{Cert.(\%)} \\
\midrule
\multicolumn{5}{l}{\textit{Skip-connected DAG}} \\
\textbf{BABR (ours)}
    & {Ref.}    & 71.5 & {Ref.}    & 24.7 \\
Best fixed path
    & -33.3 & 75.1 & -39.5 & 24.4 \\
Confidence cascade
    & -48.8 & 69.7 & -45.3 & 22.1 \\
Post-hoc deferral
    & -59.7 & 28.7 & -78.4 &  6.5 \\
AutoMix
    & -18.2 & 69.6 & -44.0 & 13.1 \\
Always-GPT
    & -62.0 & 46.9 & -69.5 & 12.5 \\
RouterDC
    & -20.8 & 69.0 & -39.7 & 13.8 \\
GraphRouter
    & -43.5 &  7.7 & {N/A}    &  0.0 \\
RouteLLM
    & -27.9 & 71.1 & -38.2 & 14.6 \\
\midrule
\multicolumn{5}{l}{\textit{Fixed chain}} \\
\textbf{BABR (ours)}
    & {Ref.}   & 69.5 & {Ref.}    & 24.7 \\
Confidence cascade
    & -39.0 & 69.7 & -44.9 & 22.1 \\
Post-hoc deferral
    & -54.0 & 28.7 & -78.2 &  6.5 \\
AutoMix
    & -26.9 & 70.3 & -47.6 & 13.1 \\
Always-GPT
    & -53.4 & 46.9 & -68.9 & 12.5 \\
CHA
    &  -7.7 & 69.6 & -35.7 & 15.8 \\
FrugalGPT
    & -66.9 & 25.6 & -78.6 &  8.8 \\
ECE
    & -33.8 & 73.6 & -56.4 & 13.5 \\
\bottomrule
\end{tabular}
}\caption{
Across-grid paired cost and certification rate over $3{,}840$
seed-specific cells per dataset--topology setting. For baseline $b$,
$\Delta C$ is the seed-balanced mean-of-ratios
$100(C_{\mathrm{BABR}}-C_b)/C_b$ over co-certified cells; negative values indicate lower cost for BABR. Cert. is the certification rate over all cells.
``Ref.'' denotes BABR, and ``N/A'' indicates no co-certified cells. All defined baseline $\Delta C$ values are statistically significant
under exact two-sided paired sign-flip tests on seed-level summaries.
}
\label{tab:macro-main}
\end{table}

\paragraph{Ablation study.}
Across the four dataset--topology settings, continuation-aware Bellman
control provides the largest efficiency gain: relative to the
risk-first ablation, BABR reduces paired trajectory cost by
$29.5$--$43.8\%$ on co-certified cells and increases the certification
rate by $3.4$--$13.2$ percentage points. Relative to a compute-matched
fixed shadow-price catalogue, boundary-adaptive generation reduces
paired cost by $12.9$--$15.4\%$ while changing certification by at most
$0.4$ percentage points. Finally, unbuffered admission
($\lambda=0$) selects cheaper policies but lowers certification by
$8.6$--$21.4$ percentage points, showing that the admission buffer
trades cost efficiency for greater one-shot certification success.

Further fixed operating-point results, action-structure visualizations,
detailed ablations, and full statistical test results are provided in
the \emph{Additional Results} section of the supplementary material.


\section{Conclusions}

In this work, we introduced \textbf{Boundary-Adaptive Bellman Routing}
(BABR), a certified constrained-control framework for minimizing
expected trajectory cost in multi-stage LLM routing under explicit
selective-risk and minimum-automation constraints. BABR routes each
query not only according to the estimated risk of the current answer,
but also according to whether any legal continuation is worth its
trajectory cost. Across MMLU and HotpotQA, under both fixed-chain
cascades and skip-connected routing DAGs, BABR lowers paired trajectory
cost by $7.7$--$78.6\%$ on co-certified cells in every evaluable
aggregate comparison with strong topology-matched baselines, while maintaining a certified operating region comparable to, and
often larger than, those of the baselines. We
further provided theoretical guarantees characterizing the structured
commit--continue--defer form of the induced Bellman policy, its
within-class population cost near-optimality, and the joint
finite-sample validity of selective risk and minimum automation
coverage. To the best of our knowledge, BABR is the first framework to
combine post-call trajectory-cost optimization for multi-stage LLM
routing over fixed acyclic model graphs with finite-sample guarantees
on both constraints.




\bibliography{aaai2027}


\clearpage

\section*{Supplementary Material}

\setcounter{section}{0}
\setcounter{subsection}{0}
\setcounter{subsubsection}{0}
\setcounter{equation}{0}
\setcounter{figure}{0}
\setcounter{table}{0}
\setcounter{algorithm}{0}
\setcounter{lemma}{0}
\setcounter{proposition}{0}
\setcounter{corollary}{0}

\setcounter{secnumdepth}{2}
\renewcommand{\thesection}{S\arabic{section}}
\renewcommand{\thesubsection}{\thesection.\arabic{subsection}}
\renewcommand{\thesubsubsection}{\thesubsection.\arabic{subsubsection}}
\renewcommand{\theequation}{S\arabic{equation}}
\renewcommand{\thefigure}{S\arabic{figure}}
\renewcommand{\thetable}{S\arabic{table}}
\renewcommand{\thealgorithm}{S\arabic{algorithm}}
\renewcommand{\thelemma}{S\arabic{lemma}}
\renewcommand{\theproposition}{S\arabic{proposition}}
\renewcommand{\thecorollary}{S\arabic{corollary}}

\noindent
This supplementary material provides the complete BABR procedure,
full theoretical assumptions and proofs, implementation and baseline
specifications, and expanded empirical results for the main paper.
Unless restated, notation follows the main paper.

\section{Complete BABR Procedure}
\label{sec:supp-procedure}

This section specifies the complete data discipline, deterministic
conventions, boundary-adaptive price generator, full-fitting-split
refit, confidence-budget allocation, and terminal return conditions
used by BABR. Notation not redefined here follows the main paper.

\subsection{Notation and Data-Split Discipline}
\label{sec:supp-splits}

The four primary samples
$D_{\mathrm{fit}}$, $D_{\mathrm{opt}}$,
$D_{\mathrm{cert}}$, and $D_{\mathrm{test}}$ are pairwise disjoint.
For a finite labeled sample $E$ and a deterministic policy $\pi$, let
\begin{equation}
\begin{aligned}
M_E(\pi)
&:=\sum_{(X_i,Y_i)\in E} A_\pi(X_i),\\
K_E(\pi)
&:=\sum_{(X_i,Y_i)\in E} W_\pi(X_i,Y_i),\\
\widehat C_E(\pi)
&:=\frac{1}{|E|}\sum_{(X_i,Y_i)\in E} C_\pi(X_i).
\end{aligned}
\label{eq:supp-empirical-statistics}
\end{equation}
Thus, $M_E(\pi)$ is the automated-response count,
$K_E(\pi)$ is the incorrect-automated-response count, and
$\widehat C_E(\pi)$ is empirical mean trajectory cost.

BABR uses the four primary samples as follows.
\begin{enumerate}
    \item $D_{\mathrm{fit}}$ is the only primary sample used to fit
    state models and generate the candidate class. During boundary
    generation it is partitioned once into equal, disjoint internal
    portions
    \[
    D_{\mathrm{fit}}
    =
    D_{\mathrm{fit}}^{\mathrm{tr}}
    \mathbin{\dot\cup}
    D_{\mathrm{fit}}^{\mathrm{ho}}.
    \]
    The internal training portion fits provisional state models and
    Bellman policies. The internal holdout portion evaluates their
    risk, coverage, and cost behavior and determines subsequent price
    probes. After the normalized price set is frozen, these
    provisional policies are discarded and every retained policy is
    refitted on all of $D_{\mathrm{fit}}$.

    \item $D_{\mathrm{opt}}$ is opened only after the final candidate
    class has been frozen. It computes each candidate's empirical cost,
    confidence allocation, Clopper--Pearson bounds, and admission
    status, and it selects the exact empirical minimum-cost admitted
    candidate.

    \item $D_{\mathrm{cert}}$ remains sealed until one policy and its
    confidence allocation have been selected and frozen. It is used
    once for the final joint selective-risk and automation-coverage
    certificate.

    \item $D_{\mathrm{test}}$ is used only to evaluate and report the
    already frozen procedure. It does not affect model fitting, price
    generation, policy selection, confidence allocation, or
    certification.
\end{enumerate}

The normalized price schedule, admission parameters, feature maps,
model-fitting procedures, and all tie rules are fixed before
$D_{\mathrm{cert}}$ is opened. Consequently, conditional on
$D_{\mathrm{fit}}$, the class $\Pi_{\mathrm{BABR}}$ is finite and
fixed before $D_{\mathrm{opt}}$ is analyzed. The reported experiments
use $(\lambda,\rho)=(2,0.2)$ and an internal 50/50 partition of
$D_{\mathrm{fit}}$.

\subsection{Deterministic Tie-Breaking}
\label{sec:supp-tie-breaking}

For every post-call state, BABR selects the first minimizing action
under the fixed priority order
\begin{equation}
\mathrm{Commit}
\succ
\mathrm{Invoke}(j_1)
\succ\cdots\succ
\mathrm{Invoke}(j_m)
\succ
\mathrm{Defer},
\label{eq:supp-action-priority}
\end{equation}
where the legal successors are ordered so that
$c_{j_1}\leq\cdots\leq c_{j_m}$. Successors with equal call cost are
ordered by a fixed graph index. At a terminal vertex, the order reduces
to $\mathrm{Commit}\succ\mathrm{Defer}$.

The implementation compares computed floating-point action values
directly and applies no additional numerical tolerance. Hence the
priority in Eq.~\eqref{eq:supp-action-priority} is invoked only when
the represented action values compare as exactly equal. This rule is
fixed before fitting and is used during provisional search, full
refitting, optimization-split evaluation, certification, and test
reporting. It is distinct from the policy-selection tie rule, which
uses the lexicographically smallest normalized price pair after an
exact empirical-cost tie.

\subsection{Generator Details}
\label{sec:supp-generator}

\paragraph{Normalized prices and fixed search schedule.}
Assume that at least one model or human action cost is positive, and
define
\[
S_c:=\max\{h,\max_{v\in\mathcal V}c_v\},
\qquad
\bar\mu:=\frac{\mu\alpha}{S_c},
\qquad
\bar\nu:=\frac{\nu}{S_c}.
\]
Thus, a normalized pair $(\bar\mu,\bar\nu)$ corresponds to
$\mu=S_c\bar\mu/\alpha$ and $\nu=S_c\bar\nu$.
The normalized coverage-price ladder is
\begin{equation}
\mathcal N_{\nu}
:=
\{0\}\cup\operatorname{GeomSpace}(0.002,4.0,24),
\label{eq:supp-nu-ladder}
\end{equation}
which contains 25 rungs. Here,
$\operatorname{GeomSpace}(a,b,m)$ denotes the $m$ geometrically
spaced values including the endpoints $a$ and $b$. The initial
normalized risk-price hint is $\bar\mu_0=1.0$.

At a fixed rung $\bar\nu$, each proposed $\bar\mu$ is converted to
$(\mu,\nu)$ and passed to the continuation-aware Bellman constructor.
The commit-risk models are fitted on
$D_{\mathrm{fit}}^{\mathrm{tr}}$ and reused across all price pairs,
whereas the continuation regressors and induced policy are refitted
for every pair because their targets depend on $(\mu,\nu)$. The
resulting provisional policy is evaluated on
$D_{\mathrm{fit}}^{\mathrm{ho}}$ using the confidence-allocation and
admission rules in Section~\ref{sec:supp-confidence-allocation}.
Only these held-out fitting-split statistics guide the search.

For each $\bar\nu$ rung, the generator executes at most eight
geometric bracket expansions around the current $\bar\mu$ hint, using
halvings and doublings, to locate a change in the buffered risk-side
predicate
\begin{equation}
U_{\mathrm{ho}}(\pi)
+
\min\{\lambda w_{r,\mathrm{ho}}(\pi),\rho\alpha\}
\leq\alpha.
\label{eq:supp-search-risk-side}
\end{equation}
When a bracket is available, the generator performs six geometric
bisections with midpoint
\begin{equation}
\bar\mu_{\mathrm{mid}}
:=
\sqrt{\bar\mu_{\mathrm{lo}}\bar\mu_{\mathrm{hi}}}.
\label{eq:supp-geometric-midpoint}
\end{equation}
At fixed $\bar\nu$, \textsc{RiskBoundaryProbes} returns all queried price pairs and held-out records, an optional boundary record, and a next-rung hint. If the incoming record has $M_{\mathrm{ho}}=0$, or eight doublings fail to satisfy Eq.~\eqref{eq:supp-search-risk-side}, it returns no boundary record and leaves the hint unchanged. If eight halvings remain satisfying, the smallest probed price is returned as both the boundary record and the next hint. Otherwise, the post-bisection satisfying price serves both roles. All evaluated probes are retained, and the search uses no data-dependent convergence stopping rule.

\paragraph{Guard probes.}
A rung contributes a boundary record only when
\textsc{RiskBoundaryProbes} returns one, namely the post-bisection
satisfying record or, after eight satisfying halvings, the smallest
probed record. Among boundary records satisfying both the
buffered risk condition in Eq.~\eqref{eq:supp-search-risk-side} and
the held-out coverage condition $L_{\mathrm{ho}}(\pi)\geq\kappa$,
let $(\bar\mu_{\mathrm{best}},\bar\nu_{\mathrm{best}})$ denote
the record with the smallest held-out trajectory cost, with
lexicographic price order breaking exact cost ties. When such a record
exists, the generator additionally evaluates
\begin{equation}
(\bar\mu_{\mathrm{guard}},\bar\nu_{\mathrm{best}}),
\qquad
\bar\mu_{\mathrm{guard}}
\in
\{0.9,0.8,0.7,0.6,0.5\}\bar\mu_{\mathrm{best}}.
\label{eq:supp-guard-probes}
\end{equation}
These lower-$\bar\mu$ probes preserve candidates on the lower-cost
side of the empirical boundary. If no provisional policy is fully
admitted on $D_{\mathrm{fit}}^{\mathrm{ho}}$, no guard anchor is
available and the generator retains the probes produced by the fixed
ladder search.

\paragraph{Canonicalization and two-phase fitting.}
Every queried normalized price pair is canonicalized as
\begin{equation}
\operatorname{canon}(\bar\mu,\bar\nu)
:=
\bigl(
\operatorname{round}(\bar\mu,6),
\operatorname{round}(\bar\nu,6)
\bigr).
\label{eq:supp-price-canonicalization}
\end{equation}
Duplicate canonical pairs are removed, and the remaining pairs are
stored in lexicographic order. No policy behavior, trajectory, cost,
or admission statistic from $D_{\mathrm{opt}}$ is used to deduplicate
or modify the set. The provisional policies are then discarded. After
$\overline\Lambda_{\mathrm{BA}}$ is frozen, Algorithm~\ref{alg:supp-refit-class}
refits one complete policy per retained pair on all of
$D_{\mathrm{fit}}$, including every price-dependent continuation
regressor.

Algorithm~\ref{alg:supp-generate-prices} gives the price-generation
procedure. In the pseudocode, \textsc{RiskBoundaryProbes} implements the
rung-wise search and return convention specified above, while
\textsc{EvaluateForAdmission} computes the statistics and bounds
defined in Section~\ref{sec:supp-confidence-allocation}.

\begin{algorithm}[t]
\caption{\textsc{GenerateBoundaryPrices}}
\label{alg:supp-generate-prices}
\begin{algorithmic}[1]
\Require $D_{\mathrm{fit}}$; graph $\mathcal G$; costs
$\{c_v\}_{v\in\mathcal V},h$; targets
$\alpha,\kappa,\delta$; buffer parameters $\lambda,\rho$
\Require Ladder $\mathcal N_{\nu}$ from
Eq.~\eqref{eq:supp-nu-ladder}; initial hint $\bar\mu_0=1$;
expansion budget $8$; bisection budget $6$
\Ensure Retained normalized price set $\overline\Lambda_{\mathrm{BA}}$
\State Split $D_{\mathrm{fit}}$ into equal, disjoint
$D_{\mathrm{fit}}^{\mathrm{tr}}$ and
$D_{\mathrm{fit}}^{\mathrm{ho}}$
\State Fit calibrated commit-risk models $\widehat p^{\mathrm{tr}}$
on $D_{\mathrm{fit}}^{\mathrm{tr}}$
\State $\mathcal P\gets\varnothing$, $\mathcal R\gets\varnothing$,
$\mathcal B\gets\varnothing$, $\bar\mu_{\mathrm{hint}}\gets1$
\ForAll{$\bar\nu\in\mathcal N_{\nu}$ in increasing order}
    \State $(\mathcal P_{\bar\nu},\mathcal R_{\bar\nu},
    b_{\bar\nu},\bar\mu_{\mathrm{next}})\gets$
    \Statex \hspace{1em}
    \textproc{RiskBoundaryProbes}%
    $\bigl(D_{\mathrm{fit}}^{\mathrm{tr}},
    D_{\mathrm{fit}}^{\mathrm{ho}},$
    \Statex \hspace{3em}
    $\widehat p^{\mathrm{tr}},\mathcal G,\{c_v\},h,
    \alpha,\kappa,\delta,\lambda,\rho,$
    $\bar\nu,\bar\mu_{\mathrm{hint}},8,6\bigr)$
    \State $\mathcal P\gets\mathcal P\cup\mathcal P_{\bar\nu}$
    \State $\mathcal R\gets\mathcal R\cup\mathcal R_{\bar\nu}$
    \If{$b_{\bar\nu}$ is defined}
        \State $\mathcal B\gets\mathcal B\cup\{b_{\bar\nu}\}$
    \EndIf
    \State $\bar\mu_{\mathrm{hint}}\gets\bar\mu_{\mathrm{next}}$
\EndFor
\If{$\mathcal B$ contains at least one fully admitted boundary record}
    \State $(\bar\mu_{\mathrm{best}},\bar\nu_{\mathrm{best}})
    \gets\arg\min (\widehat C_{\mathrm{ho}},\bar\mu,\bar\nu)$
    \Statex \hspace{1em}over fully admitted records in $\mathcal B$
    \ForAll{$r\in\{0.9,0.8,0.7,0.6,0.5\}$}
        \State $(\bar\mu_g,\bar\nu_g)
        \gets(r\bar\mu_{\mathrm{best}},\bar\nu_{\mathrm{best}})$
        \State Fit the provisional Bellman policy for
        $(\bar\mu_g,\bar\nu_g)$ on $D_{\mathrm{fit}}^{\mathrm{tr}}$
        \State Evaluate it on $D_{\mathrm{fit}}^{\mathrm{ho}}$ and
        append its record to $\mathcal R$
        \State $\mathcal P\gets\mathcal P\cup
        \{(\bar\mu_g,\bar\nu_g)\}$
    \EndFor
\EndIf
\State $\overline\Lambda_{\mathrm{BA}}
\gets\operatorname{SortLex}
\bigl(\operatorname{Unique}\{\operatorname{canon}(p):p\in\mathcal P\}\bigr)$
\State Discard every provisional policy and internal-search record
\State \Return $\overline\Lambda_{\mathrm{BA}}$
\end{algorithmic}
\end{algorithm}

\begin{algorithm*}[!t]
\caption{\textsc{RefitBellmanClass}}
\label{alg:supp-refit-class}
\begin{algorithmic}[1]
\Require Full fitting sample $D_{\mathrm{fit}}$; retained set
$\overline\Lambda_{\mathrm{BA}}$; graph $\mathcal G$; costs
$\{c_v\}_{v\in\mathcal V},h$; risk target $\alpha$; fixed feature
maps and tie rule
\Ensure Frozen class $\Pi_{\mathrm{BABR}}$
\State $S_c\gets\max\{h,\max_{v\in\mathcal V}c_v\}$
\State Fit calibrated commit-risk models $\widehat p$ on all of
$D_{\mathrm{fit}}$
\State $\Pi_{\mathrm{BABR}}\gets\varnothing$
\ForAll{$(\bar\mu,\bar\nu)\in\overline\Lambda_{\mathrm{BA}}$
in lexicographic order}
    \State $\mu\gets S_c\bar\mu/\alpha$,
    $\nu\gets S_c\bar\nu$
    \State Initialize empty continuation-model collection
    $\mathcal M_{\mu,\nu}$
    \ForAll{$v\in\mathcal V$ in reverse topological order}
        \If{$\operatorname{Succ}(v)=\varnothing$}
            \ForAll{fitting records with post-call state $S$ at $v$}
                \State $\widehat Q_{\mathrm{Commit}}^{\mu,\nu}(S)
                \gets\mu(\widehat p(S)-\alpha)-\nu$
                \State $\widehat Q_{\mathrm{Defer}}^{\mu,\nu}(S)
                \gets h$
                \State Evaluate $\widehat V^{\mu,\nu}(S)$ on fitting
                records and define $\pi_{\mu,\nu}(S)$ for every
                reachable state at $v$ by the fixed minimum-action rule
            \EndFor
        \Else
            \ForAll{$j\in\operatorname{Succ}(v)$}
                \State Form targets
                $\widehat V^{\mu,\nu}(S'_j)$ from the already fitted
                successor state reached by invoking $j$
                \State Fit the edge-specific continuation regressor
                $\widehat G_j^{\mu,\nu}$ on path-legal features $F(S)$
                using all applicable records in $D_{\mathrm{fit}}$
                \State Add $\widehat G_j^{\mu,\nu}$ to
                $\mathcal M_{\mu,\nu}$
            \EndFor
            \ForAll{fitting records with post-call state $S$ at $v$}
                \State $\widehat Q_{\mathrm{Commit}}^{\mu,\nu}(S)
                \gets\mu(\widehat p(S)-\alpha)-\nu$
                \State $\widehat Q_{\mathrm{Defer}}^{\mu,\nu}(S)
                \gets h$
                \ForAll{$j\in\operatorname{Succ}(v)$}
                    \State $\widehat Q_{\mathrm{Invoke}(j)}^{\mu,\nu}(S)
                    \gets c_j+\widehat G_j^{\mu,\nu}(S)$
                \EndFor
                \State Evaluate $\widehat V^{\mu,\nu}(S)$ on fitting
                records and define $\pi_{\mu,\nu}(S)$ for every
                reachable state at $v$ by the fixed minimum-action rule
            \EndFor
        \EndIf
    \EndFor
    \State Store the complete policy $\pi_{\mu,\nu}$ together with
    $\widehat p$, $\mathcal M_{\mu,\nu}$, and its normalized price pair
    \State Append the price-indexed policy record to
    $\Pi_{\mathrm{BABR}}$
\EndFor
\State Freeze all fitted components, price provenance, and tie rules
\State \Return $\Pi_{\mathrm{BABR}}$
\end{algorithmic}
\end{algorithm*}

\subsection{Confidence-Budget Allocation}
\label{sec:supp-confidence-allocation}

The same prespecified confidence-allocation rule is used when evaluating
provisional policies on $D_{\mathrm{fit}}^{\mathrm{ho}}$ and final
candidates on $D_{\mathrm{opt}}$. We use exact one-sided
Clopper--Pearson bounds~\citep{clopper1934use}. Let $E$ denote either
evaluation sample, and define
\begin{equation}
\Delta_\delta
:=
\{0.1\delta,0.2\delta,\ldots,0.9\delta\}.
\label{eq:supp-delta-grid}
\end{equation}
For a policy $\pi$ with $M_E(\pi)>0$ and a candidate allocation
$d\in\Delta_\delta$, define the unbuffered minimum slack
\begin{equation}
\begin{aligned}
s_{E,\pi}(d)
:=
\min\Bigl\{
&\alpha-U_{\mathrm{CP}}
\bigl(K_E(\pi),M_E(\pi);d\bigr),\\
&L_{\mathrm{CP}}
\bigl(M_E(\pi),|E|;\delta-d\bigr)-\kappa
\Bigr\}.
\end{aligned}
\label{eq:supp-allocation-score}
\end{equation}
BABR chooses
\begin{equation}
\delta_{r,E}(\pi)
\in
\arg\max_{d\in\Delta_\delta}s_{E,\pi}(d),
\qquad
\delta_{c,E}(\pi)
:=
\delta-\delta_{r,E}(\pi),
\label{eq:supp-confidence-allocation}
\end{equation}
with ties resolved in favor of the smallest
$\delta_{r,E}(\pi)$. The resulting one-sided bounds are
\begin{equation}
\begin{aligned}
U_E(\pi)
&:=U_{\mathrm{CP}}
\bigl(K_E(\pi),M_E(\pi);\delta_{r,E}(\pi)\bigr),\\
L_E(\pi)
&:=L_{\mathrm{CP}}
\bigl(M_E(\pi),|E|;\delta_{c,E}(\pi)\bigr),\\
w_{r,E}(\pi)
&:=U_E(\pi)-\frac{K_E(\pi)}{M_E(\pi)}.
\end{aligned}
\label{eq:supp-evaluation-bounds}
\end{equation}
For $M_E(\pi)>0$, the full admission indicator is
\begin{equation}
\mathsf{Adm}_E(\pi)
:=
\mathbf 1\!\left\{
\begin{aligned}
U_E(\pi)+\min\{\lambda w_{r,E}(\pi),\rho\alpha\}
&\leq\alpha,\\
L_E(\pi)&\geq\kappa
\end{aligned}
\right\}.
\label{eq:supp-admission-indicator}
\end{equation}
We set $\mathsf{Adm}_E(\pi)=0$ when $M_E(\pi)=0$.
The allocation score in Eq.~\eqref{eq:supp-allocation-score} uses
unbuffered Clopper--Pearson slacks. The certificate-aware buffer is
applied only after the allocation has been chosen. When
$E=D_{\mathrm{opt}}$, the allocation associated with the selected
policy is frozen before $D_{\mathrm{cert}}$ is opened. This
optimization-split allocation determines the two failure probabilities
used in the final certificate; it does not itself constitute that
certificate.

\subsection{Selection and Certification Edge Cases}
\label{sec:supp-edge-cases}

The following conventions complete the procedure.

\paragraph{Canonical price duplicates.}
Price pairs that become identical under
Eq.~\eqref{eq:supp-price-canonicalization} are represented once in
$\overline\Lambda_{\mathrm{BA}}$. The final class is a
price-indexed collection. Distinct canonical pairs are not removed
because they happen to induce identical behavior on
$D_{\mathrm{opt}}$.

\paragraph{Zero automated responses during search or selection.}
If $M_E(\pi)=0$ for
$E\in\{D_{\mathrm{fit}}^{\mathrm{ho}},D_{\mathrm{opt}}\}$, selective
risk and its confidence allocation are not evaluated. The policy is
not treated as admitted. In particular, candidates with
$M_{\mathrm{opt}}(\pi)=0$ are excluded from optimization-split
selection.

\paragraph{No optimization-split candidate.}
Let
\[
\widehat\Pi_{\mathrm{adm}}
:=
\{\pi\in\Pi_{\mathrm{BABR}}:
\mathsf{Adm}_{D_{\mathrm{opt}}}(\pi)=1\}.
\]
If $\widehat\Pi_{\mathrm{adm}}=\varnothing$, BABR returns
\textsc{No Candidate} and does not open $D_{\mathrm{cert}}$ for a
policy certification attempt.

\paragraph{Exact empirical-cost ties.}
If multiple admitted policies attain exactly the same unrounded value
of $\widehat C_{\mathrm{opt}}$, BABR selects the policy associated
with the lexicographically smallest normalized pair
$(\bar\mu,\bar\nu)$. This order is applied only after empirical cost
and admission have been evaluated.

\paragraph{Zero automated responses on the certification sample.}
If the selected policy produces $M_{\mathrm{cert}}=0$, BABR returns
\textsc{No Certificate}. The selective-risk upper bound is not used to
bypass the positive automation requirement.

\paragraph{Failed final bounds.}
For $M_{\mathrm{cert}}>0$, the selected policy is returned as
\textsc{Certified} only when
\[
\begin{aligned}
U_{\mathrm{CP}}
(K_{\mathrm{cert}},M_{\mathrm{cert}};
\widehat\delta_r)
&\leq\alpha,\\
L_{\mathrm{CP}}
(M_{\mathrm{cert}},n_{\mathrm{cert}};
\widehat\delta_c)
&\geq\kappa.
\end{aligned}
\]
If either inequality fails, BABR returns
\textsc{No Certificate}.

\paragraph{No same-sample fallback.}
After $D_{\mathrm{cert}}$ has been observed, the selected policy, its
fitted components, its price pair, its confidence allocation, and any
fallback policy may not be modified and retested on that same sample.
A subsequent attempt requires a fresh independent certification sample
or a procedure with an explicit multiplicity correction fixed in
advance.

\paragraph{Report-only test sample.}
The outcome on $D_{\mathrm{cert}}$ determines whether the selected
policy receives a certificate. Quantities computed on
$D_{\mathrm{test}}$ are descriptive and do not alter
\textsc{Certified}, \textsc{No Candidate}, or
\textsc{No Certificate}.

\section{Proofs of the Theoretical Guarantees}
\label{sec:supp-theory}

This section proves the three theorems stated in the main paper and
first records a supporting Bellman-optimality lemma. Theorem 1
characterizes the structured action regions of a fixed-shadow-price
Bellman policy under explicit order conditions. Theorem 2 establishes
population cost near-optimality relative to an explicit
population-margin subset of the frozen generated class. Theorem 3
controls the probability of returning a certified policy that violates
either deployment constraint. The final certification result requires
neither the structural assumptions of Theorem 1 nor correctly
specified risk and continuation regressors.

\subsection{Conditioning and Fixed Objects}
\label{sec:supp-conditioning}

The primary splits
$D_{\mathrm{fit}}$, $D_{\mathrm{opt}}$, and $D_{\mathrm{cert}}$
are pairwise disjoint. For the theoretical results,
$D_{\mathrm{opt}}$ and $D_{\mathrm{cert}}$ are modeled as independent
i.i.d.\ samples from the deployment distribution and are independent
of all objects constructed before they are opened. When analyzing Bellman policy construction,
we condition on the fitted commit-risk and continuation models, the
model graph, the action-cost ledger, the shadow-price pair, and the
fixed deterministic tie rule. When analyzing optimization-split
selection, we condition on $D_{\mathrm{fit}}$. Consequently,
$\Pi_{\mathrm{BABR}}$, its cardinality
$N:=|\Pi_{\mathrm{BABR}}|$, all fitted models, all retained normalized
price pairs, and the deterministic tie rule are fixed before
$D_{\mathrm{opt}}$ is sampled. All probabilities in the cost theorem
are then over the independent draw of $D_{\mathrm{opt}}$.

For the certification theorem, let $\mathcal F_{\mathrm{pre}}$ denote
the sigma-field containing all information available before
$D_{\mathrm{cert}}$ is opened. This includes
$D_{\mathrm{fit}}$, $D_{\mathrm{opt}}$, the selected policy
$\widehat\pi$, all fitted components, the selected shadow-price pair,
the deterministic tie rule, and the selected confidence allocation
$(\widehat\delta_r,\widehat\delta_c)$. Conditional on
$\mathcal F_{\mathrm{pre}}$, these objects are fixed and
$D_{\mathrm{cert}}$ remains an independent deployment sample.
$D_{\mathrm{test}}$ is not used in any theorem.







\begin{lemma}[Backward Bellman optimality]
\label{lem:supp-bellman-optimality}
Fix the fitted state models, a shadow-price pair $(\mu,\nu)$, and the
deterministic tie rule. On a finite acyclic model graph,
reverse-topological Bellman recursion returns the unique deterministic
policy that minimizes the recursively defined fitted augmented cost
from every reachable post-call state.
\end{lemma}

\begin{proof}
Assign each model vertex its maximum remaining number of edges to a
terminal vertex. At a terminal vertex, the only legal actions are
Commit and Defer. The Bellman update compares their fitted augmented
action values and selects a minimizing action, with uniqueness supplied
by the fixed tie rule. The claim therefore holds at remaining depth
zero.

Assume that the claim holds for every post-call state whose current
vertex has remaining depth at most $d$. Consider a post-call state $S$
at a vertex of remaining depth $d+1$. For every legal successor $j$,
the continuation term used in
$\widehat Q_{\mathrm{Invoke}(j)}^{\mu,\nu}(S)$ is fitted to the
successor-state value already constructed at a smaller remaining depth.
By the induction hypothesis, that value is the minimum fitted augmented
cost available after invoking $j$. Thus each fitted action value at
$S$ equals the immediate augmented action cost plus the recursively
minimal fitted continuation cost. Minimizing over the legal action set
therefore yields the minimum recursively defined fitted augmented cost
from $S$. The fixed tie rule selects one minimizer. Induction over the
finite reverse-topological order proves the result.
\end{proof}

Lemma~\ref{lem:supp-bellman-optimality} concerns the fitted
augmented-cost model. It does not assert that the fitted commit-risk or
continuation regressors equal their unknown population counterparts.

\subsection{Structured Bellman Action Regions}
\label{sec:supp-structure-proof}

Fix a nonterminal post-call vertex and a shadow-price pair
$(\mu,\nu)$. Suppress the vertex and price superscripts for readability.
Let $p$ denote the commit-risk coordinate and let $B$ denote a scalar
coordinate measuring the value of the best legal continuation. Define
\[
\widehat Q_{\mathrm{cont}}(p,B)
:=
\min_{j\in\operatorname{Succ}(v)}
\widehat Q_{\mathrm{Invoke}(j)}(p,B),
\]
where ties among minimizing successors are resolved by the fixed rule.
Let
\[
\widehat Q_{\mathrm{alt}}(p,B)
:=
\min\!\left\{
\widehat Q_{\mathrm{Defer}}(p,B),
\widehat Q_{\mathrm{cont}}(p,B)
\right\},
\]
and define
\begin{align*}
D_{\mathrm{comm}}(p,B)
&:=
\widehat Q_{\mathrm{Commit}}(p,B)
-
\widehat Q_{\mathrm{alt}}(p,B),\\
D_{\mathrm{cont}}(p,B)
&:=
\widehat Q_{\mathrm{Defer}}(p,B)
-
\widehat Q_{\mathrm{cont}}(p,B).
\end{align*}
\paragraph{Assumptions and conventions for Theorem 1.}
The structural result uses the following order and boundary
conditions.
\begin{conditionlist}{A}

    \item\label{cond:A1}
    \textbf{Commit single crossing.}
    For every fixed continuation coordinate $B$,
    $D_{\mathrm{comm}}(p,B)$ is nondecreasing in $p$.

    \item\label{cond:A2}
    \textbf{Monotone continuation advantage.}
    For every fixed commit-risk coordinate $p$,
    $D_{\mathrm{cont}}(p,B)$ is nondecreasing in $B$.

    \item\label{cond:A3}
    \textbf{Fixed deterministic ties.}
    Exact ties use the priority rule in
    Section~\ref{sec:supp-tie-breaking}: Commit precedes every
    non-commit action, every Invoke action precedes Defer, and ties
    among legal successors use the fixed successor order.

    \item\label{cond:A4}
    \textbf{Closed weak-preference sets.}
    For fixed $B$, the set
    $\{p:D_{\mathrm{comm}}(p,B)\leq 0\}$ is closed in its coordinate
    domain; for fixed $p$, the set
    $\{B:D_{\mathrm{cont}}(p,B)\geq 0\}$ is closed in its coordinate
    domain.

\end{conditionlist}

These assumptions are natural order conditions rather than parametric
or distributional assumptions. Assumption (A1) says that increasing
the estimated risk of the current answer cannot make Commit more
attractive relative to the best alternative. This is particularly
natural because the Commit action value increases affinely with $p$;
(A1) holds whenever the best alternative is independent of $p$, and
more generally whenever it does not increase faster than the Commit
risk penalty. Assumption (A2) says that a larger continuation-benefit
coordinate cannot make continuation less attractive relative to human
deferral. If $B$ is chosen as the direct advantage
$\widehat Q_{\mathrm{Defer}}-\widehat Q_{\mathrm{cont}}$, this
monotonicity holds by construction; the theorem also allows more
general monotone continuation coordinates.

Assumption (A3) affects only exact decision boundaries. Assumption
(A4) is a mild technical regularity condition that ensures the
threshold itself belongs to the corresponding weak-preference region;
it holds automatically on finite realized coordinate supports and
whenever the relevant fitted action-value differences are continuous.
No linearity, convexity, distributional form, or correct specification
of the fitted risk and continuation models is required. Calibration is
needed to interpret $p$ numerically as error risk, but not for the
order-theoretic threshold proof. The conditions are natural in the
intended coordinates, although they are not automatic for arbitrary
fitted action-value functions; Theorem 1 is explicitly conditional on
them.

\begin{claim}[Downward-closed commit region]
For each fixed $B$, the set of risk coordinates at which the Bellman
policy commits is downward closed.
\end{claim}

\begin{proof}
Because Commit has priority over the other actions at an exact tie, it
is selected exactly when $D_{\mathrm{comm}}(p,B)\leq0$. Suppose
$p_1\leq p_2$ and Commit is selected at $(p_2,B)$. Monotonicity gives
\[
D_{\mathrm{comm}}(p_1,B)
\leq
D_{\mathrm{comm}}(p_2,B)
\leq0,
\]
so Commit is also selected at $(p_1,B)$.
\end{proof}

Consequently, for each fixed $B$ there is a possibly degenerate
threshold
\[
\tau_{\mathrm{comm}}(B)
:=
\sup\left\{
 p: D_{\mathrm{comm}}(p,B)\leq0
\right\},
\]
with the usual conventions when the set is empty or contains the full
risk-coordinate domain. Closedness ensures that the threshold belongs
to the commit region whenever it lies in the coordinate domain. The
Bellman policy therefore commits for
$p\leq\tau_{\mathrm{comm}}(B)$.

\begin{claim}[Upward-closed continuation-over-deferral preference]
For each fixed $p$, the set
\[
\left\{
B:D_{\mathrm{cont}}(p,B)\geq0
\right\}
\]
is upward closed.
\end{claim}

\begin{proof}
Because every Invoke action has priority over Defer at an exact tie,
continuation is selected over deferral exactly when
$D_{\mathrm{cont}}(p,B)\geq0$. If $B_1\leq B_2$ and continuation is
selected at $(p,B_1)$, monotonicity gives
\[
D_{\mathrm{cont}}(p,B_2)
\geq
D_{\mathrm{cont}}(p,B_1)
\geq0.
\]
Thus continuation is also selected at $(p,B_2)$.
\end{proof}

Consequently, for each fixed $p$ there is a possibly degenerate
threshold
\[
\tau_{\mathrm{cont}}(p)
:=
\inf\left\{
 B: D_{\mathrm{cont}}(p,B)\geq0
\right\},
\]
with the standard conventions for empty or full sets. Closedness
ensures that the threshold belongs to the continuation region whenever
it lies in the coordinate domain.

\begin{proof}[Proof of Theorem 1 in the main paper]
The first claim yields the commit threshold
$\tau_{\mathrm{comm}}(B)$. For
$p>\tau_{\mathrm{comm}}(B)$, Commit is not selected, and the second
claim yields the continuation threshold $\tau_{\mathrm{cont}}(p)$.
The Bellman policy therefore continues when
$B\geq\tau_{\mathrm{cont}}(p)$ and otherwise defers. Whenever it
continues, it invokes a legal successor in
\[
\arg\min_{j\in\operatorname{Succ}(v)}
\widehat Q_{\mathrm{Invoke}(j)}(p,B),
\]
with the fixed successor tie rule selecting a unique minimizer. This
proves the stated possibly degenerate commit--continue--defer
partition. At a terminal vertex, continuation is unavailable, so only
the commit--defer threshold remains.
\end{proof}

This theorem characterizes the geometry of the fitted Bellman policy.
It is not a finite-sample safety statement, and the certification proof
below does not use either single-crossing assumption.

\subsection{Explicit Population-Margin Comparator}
\label{sec:supp-explicit-margins}

Condition on $D_{\mathrm{fit}}$, and write
$\Pi:=\Pi_{\mathrm{BABR}}$, $N:=|\Pi|$, and
$n:=n_{\mathrm{opt}}$. This subsection constructs population margins
by exact inversion of the finite-sample admission rule. The margins are
computed from the sample size, confidence parameters, deployment
targets, and admission procedure before $D_{\mathrm{opt}}$ is
observed. They are not defined through the realized admission behavior
of any policy.

For counts $(k,m)$ with $0\leq k\leq m\leq n$, let
\[
\mathsf{Adm}_n(k,m)
\in
\{0,1\}
\]
denote the complete deterministic BABR admission decision defined in
Section~\ref{sec:supp-confidence-allocation}. Thus
$\mathsf{Adm}_n(k,m)$ first applies the fixed confidence-allocation
rule to $(k,m,n)$, then computes the corresponding Clopper--Pearson
bounds and width-capped risk buffer. By convention,
$\mathsf{Adm}_n(k,0)=0$. This function depends on
$(\alpha,\kappa,\delta,\lambda,\rho)$, but we suppress those arguments.

Let
\[
d_0:=\min\Delta_\delta=0.1\delta.
\]
If the set below is nonempty, define the deterministic coverage-count
threshold
\begin{equation}
m_\kappa
:=
\min\left\{
 m\in\{0,\ldots,n\}:
 L_{\mathrm{CP}}(m,n;d_0)\geq\kappa
\right\}.
\label{eq:supp-coverage-count-threshold}
\end{equation}
If the set is empty, set $m_\kappa:=n+1$. Since every selected coverage
allocation satisfies $\delta_c\geq d_0$ and the Clopper--Pearson lower
bound is nondecreasing in both the success count and its failure
probability, any count $m\geq m_\kappa$ satisfies the coverage side of
the admission rule for every confidence allocation available to BABR.
If $m_\kappa=n+1$, define
$\gamma_c(\eta)=\gamma_r(\eta)=+\infty$ and
$\Pi_{\mathrm{BABR}}^{\mathrm{rob}}(\eta)=\varnothing$. In the
remainder of this subsection, assume $m_\kappa\leq n$.

For a population automation probability $q\in[0,1]$, define the exact
coverage-pass probability
\begin{equation}
\Phi_c(q)
:=
\Pr_{M\sim\operatorname{Binomial}(n,q)}(M\geq m_\kappa).
\label{eq:supp-coverage-power}
\end{equation}
The explicit coverage margin is
\begin{equation}
\gamma_c(\eta)
:=
\inf\left\{
\gamma\in[0,1-\kappa]:
\inf_{q\in[\kappa+\gamma,1]}
\Phi_c(q)
\geq
1-\frac{\eta}{4N}
\right\}.
\label{eq:supp-gamma-c}
\end{equation}
The inner infimum is attained at $q=\kappa+\gamma$ because the
binomial upper-tail probability in
\eqref{eq:supp-coverage-power} is nondecreasing in $q$.

For $m_\kappa\leq m\leq n$ and a population selective risk
$r\in[0,1]$, define the exact conditional admission probability
\begin{equation}
\Phi_r(r;m)
:=
\sum_{k=0}^{m}
\binom{m}{k}
 r^k(1-r)^{m-k}
 \mathsf{Adm}_n(k,m).
\label{eq:supp-risk-power}
\end{equation}
This expression uses the complete confidence-allocation and buffered
admission procedure, including its dependence on both $k$ and $m$.
The explicit risk margin is
\begin{equation}
\begin{aligned}
\gamma_r(\eta)
:=
\inf\biggl\{
\gamma\in[0,\alpha]:
&\ \inf_{r\in[0,\alpha-\gamma]}
\min_{m_\kappa\leq m\leq n}
\Phi_r(r;m)\\
&\ \geq
1-\frac{\eta}{4N}
\biggr\}.
\end{aligned}
\label{eq:supp-gamma-r}
\end{equation}
If either defining set in
\eqref{eq:supp-gamma-c} or \eqref{eq:supp-gamma-r} is empty, the
corresponding margin is defined as $+\infty$, and the robust comparator
below is empty. Otherwise both margins are finite and can be computed
by finite binomial summation and compact one-dimensional minimization. Continuity of the finite-binomial power functions and compactness of
the defining domains imply that these finite infima are attained. Their
arguments display the dependence on
$n_{\mathrm{opt}}$, $N$, $\eta$, $\delta$, $\lambda$, $\rho$,
$\alpha$, $\kappa$, and the exact confidence-allocation rule.

Define the explicit population-margin comparator
\begin{equation}
\begin{aligned}
\Pi_{\mathrm{BABR}}^{\mathrm{rob}}(\eta)
:=
\bigl\{\pi\in\Pi_{\mathrm{BABR}}:
&\ R_{\mathrm{sel}}(\pi)
\leq
\alpha-\gamma_r(\eta),\\
&\ \operatorname{Cov}(\pi)
\geq
\kappa+\gamma_c(\eta)
\bigr\}.
\end{aligned}
\label{eq:supp-robust-class}
\end{equation}

\begin{lemma}[Explicit-margin simultaneous admission]
\label{lem:supp-robust-admission}
Conditional on $D_{\mathrm{fit}}$, with probability at least
$1-\eta/2$ over $D_{\mathrm{opt}}$, every policy in
$\Pi_{\mathrm{BABR}}^{\mathrm{rob}}(\eta)$ satisfies the BABR
optimization-split admission rule.
\end{lemma}

\begin{proof}
Fix
$\pi\in\Pi_{\mathrm{BABR}}^{\mathrm{rob}}(\eta)$, and write
\[
q:=\operatorname{Cov}(\pi),
\qquad
r:=R_{\mathrm{sel}}(\pi).
\]
Because $q\geq\kappa+\gamma_c(\eta)>0$, $r$ is well defined. On an
independent optimization sample, let
$M:=M_{\mathrm{opt}}(\pi)$ and
$K:=K_{\mathrm{opt}}(\pi)$. Then
\[
M\sim\operatorname{Binomial}(n,q),
\qquad
K\mid M=m\sim\operatorname{Binomial}(m,r).
\]
The definition of $\gamma_c(\eta)$ gives
\[
\Pr(M<m_\kappa)
\leq
\frac{\eta}{4N}.
\]
Conditional on any $M=m\geq m_\kappa$, the definition of
$\gamma_r(\eta)$ gives
\[
\Pr\!\left(
\mathsf{Adm}_n(K,m)=0
\mid M=m
\right)
\leq
\frac{\eta}{4N}.
\]
Therefore
\begin{align*}
&\Pr\!\left(
\mathsf{Adm}_n(K,M)=0
\right)\\
&\quad\leq
\Pr(M<m_\kappa)
+
\sum_{m=m_\kappa}^{n}
\Pr(M=m)\\
&\qquad\qquad\times
\Pr\!\left(
\mathsf{Adm}_n(K,m)=0
\mid M=m
\right)\\
&\quad\leq
\frac{\eta}{2N}.
\end{align*}
A union bound over the at most $N$ policies in
$\Pi_{\mathrm{BABR}}^{\mathrm{rob}}(\eta)$ proves the simultaneous
probability bound $1-\eta/2$.
\end{proof}

The comparator is nonempty exactly when the frozen generated class
contains at least one policy whose population risk and coverage slacks
exceed $\gamma_r(\eta)$ and $\gamma_c(\eta)$, respectively. The
margins are power inversions of the actual finite-sample admission rule,
not asymptotic approximations. For fixed $N$, $\eta$, and admission
parameters, standard consistency of binomial confidence bounds implies
that both margins vanish as $n_{\mathrm{opt}}\to\infty$ whenever
$\alpha>0$ and $\kappa<1$. In particular, the cap $\rho\alpha$ does
not force a nonvanishing asymptotic shrinkage because the underlying
Clopper--Pearson widths vanish.

\subsection{Within-Class Population Cost Near-Optimality}
\label{sec:supp-cost-proof}

Continue to condition on $D_{\mathrm{fit}}$, so that
$\Pi:=\Pi_{\mathrm{BABR}}$ is fixed and finite with cardinality $N$.
Assume
\[
0\leq C_\pi(X)\leq C_{\max}
\qquad
\text{for every }\pi\in\Pi.
\]
For $D_{\mathrm{opt}}=\{(X_i,Y_i)\}_{i=1}^{n}$, define
\begin{align*}
\widehat C_{\mathrm{opt}}(\pi)
&:=
\frac{1}{n}\sum_{i=1}^{n}C_\pi(X_i),\\
\beta_C(\eta)
&:=
C_{\max}
\sqrt{\frac{\log(4N/\eta)}{2n}}.
\end{align*}

\begin{claim}[Uniform cost concentration]
With probability at least $1-\eta/2$ over $D_{\mathrm{opt}}$,
\[
\sup_{\pi\in\Pi}
\left|
\widehat C_{\mathrm{opt}}(\pi)-C(\pi)
\right|
\leq
\beta_C(\eta).
\]
\end{claim}

\begin{proof}
For each fixed $\pi\in\Pi$, Hoeffding's inequality gives
\begin{align*}
&\Pr\!\left(
\left|
\widehat C_{\mathrm{opt}}(\pi)-C(\pi)
\right|
>
\beta_C(\eta)
\right)\\
&\qquad\leq
2\exp\!\left(
-\frac{2n\beta_C(\eta)^2}{C_{\max}^2}
\right)
=
\frac{\eta}{2N}.
\end{align*}
A union bound over the $N$ frozen policies proves the claim.
\end{proof}

\begin{proof}[Proof of Theorem 2 in the main paper]
Assume
$\Pi_{\mathrm{BABR}}^{\mathrm{rob}}(\eta)\neq\varnothing$, and let
\[
\pi^\star
\in
\arg\min_{\pi\in\Pi_{\mathrm{BABR}}^{\mathrm{rob}}(\eta)}
C(\pi).
\]
On the intersection of the event in
Lemma~\ref{lem:supp-robust-admission} and the uniform cost-concentration
event, $\pi^\star$ is admitted and the admitted set is nonempty.
Because BABR exactly minimizes empirical trajectory cost over the
admitted members of the frozen class,
\[
\widehat C_{\mathrm{opt}}(\widehat\pi)
\leq
\widehat C_{\mathrm{opt}}(\pi^\star).
\]
Applying uniform cost concentration to both policies yields
\begin{align*}
C(\widehat\pi)
&\leq
\widehat C_{\mathrm{opt}}(\widehat\pi)+\beta_C(\eta)\\
&\leq
\widehat C_{\mathrm{opt}}(\pi^\star)+\beta_C(\eta)\\
&\leq
C(\pi^\star)+2\beta_C(\eta).
\end{align*}
The robust-admission and cost-concentration events each fail with
probability at most $\eta/2$, so both hold with probability at least
$1-\eta$. Substituting the definition of $\beta_C(\eta)$ gives the
bound stated in Theorem 2 of the main paper.
\end{proof}

The selected policy $\widehat\pi$ need not itself belong to
$\Pi_{\mathrm{BABR}}^{\mathrm{rob}}(\eta)$. The theorem controls
finite-sample cost-selection error relative to the best explicitly
margin-feasible member of the generated class. It does not certify
$\widehat\pi$ on $D_{\mathrm{opt}}$, control the difference between
the best robust policy and the best merely feasible policy, or control
the representation gap to the continuous shadow-price family,
unrestricted deterministic routing policies, or randomized routing
policies. Deployment validity is provided separately by Theorem 3.

\subsection{One-Shot Risk and Coverage Certification}
\label{sec:supp-cert-proof}

Conditional on $\mathcal F_{\mathrm{pre}}$, define
\[
p_{\widehat\pi}
:=
\Pr(A_{\widehat\pi}=1)
\]
and, whenever $p_{\widehat\pi}>0$,
\[
q_{\widehat\pi}
:=
\Pr(W_{\widehat\pi}=1\mid A_{\widehat\pi}=1)
=
R_{\mathrm{sel}}(\widehat\pi).
\]

\begin{proof}[Proof of Theorem 3 in the main paper]
Condition on $\mathcal F_{\mathrm{pre}}$. If $p_{\widehat\pi}=0$, then
$M_{\mathrm{cert}}=0$ almost surely and certification is impossible
because $\kappa>0$; the result is immediate. Hence assume
$p_{\widehat\pi}>0$, so $q_{\widehat\pi}$ is well defined. For the independent
certification examples, let
$A_i:=A_{\widehat\pi}(X_i)$ and
$W_i:=W_{\widehat\pi}(X_i,Y_i)$. Then
$A_1,\ldots,A_{n_{\mathrm{cert}}}$ are i.i.d. Bernoulli random
variables with success probability $p_{\widehat\pi}$, so
\[
M_{\mathrm{cert}}
=
\sum_{i=1}^{n_{\mathrm{cert}}}A_i
\sim
\operatorname{Binomial}
(n_{\mathrm{cert}},p_{\widehat\pi}).
\]
The joint outcome for each example has three categories: human defer,
correct automated commit, and incorrect automated commit. Conditional
on $M_{\mathrm{cert}}=m>0$, the automated examples are i.i.d. with
conditional error probability $q_{\widehat\pi}$, and hence
\[
K_{\mathrm{cert}}
\mid
M_{\mathrm{cert}}=m
\sim
\operatorname{Binomial}(m,q_{\widehat\pi}).
\]
For each fixed $m>0$, one-sided Clopper--Pearson validity gives
\[
\Pr\!\left(
q_{\widehat\pi}
>
U_{\mathrm{CP}}
(K_{\mathrm{cert}},m;\widehat\delta_r)
\,\middle|\,
M_{\mathrm{cert}}=m,\mathcal F_{\mathrm{pre}}
\right)
\leq
\widehat\delta_r.
\]
Averaging over $m>0$ yields
\[
\Pr\!\left(
q_{\widehat\pi}
>
U_{\mathrm{CP}}
(K_{\mathrm{cert}},M_{\mathrm{cert}};\widehat\delta_r),
\ M_{\mathrm{cert}}>0
\,\middle|\,
\mathcal F_{\mathrm{pre}}
\right)
\leq
\widehat\delta_r.
\]
The coverage count is binomial directly, so
\[
\Pr\!\left(
p_{\widehat\pi}
<
L_{\mathrm{CP}}
(M_{\mathrm{cert}},n_{\mathrm{cert}};\widehat\delta_c)
\,\middle|\,
\mathcal F_{\mathrm{pre}}
\right)
\leq
\widehat\delta_c.
\]
A union bound and
$\widehat\delta_r+\widehat\delta_c=\delta$ imply simultaneous
validity of both bounds with conditional probability at least
$1-\delta$.

If $M_{\mathrm{cert}}=0$, the coverage lower bound is zero, so it
cannot exceed $\kappa>0$ and BABR cannot return \textsc{Certified}.
On the simultaneous-validity event, whenever BABR does return
\textsc{Certified},
\[
R_{\mathrm{sel}}(\widehat\pi)
=q_{\widehat\pi}
\leq
U_{\mathrm{CP}}
(K_{\mathrm{cert}},M_{\mathrm{cert}};\widehat\delta_r)
\leq
\alpha,
\]
and
\[
\operatorname{Cov}(\widehat\pi)
=p_{\widehat\pi}
\geq
L_{\mathrm{CP}}
(M_{\mathrm{cert}},n_{\mathrm{cert}};\widehat\delta_c)
\geq
\kappa.
\]
Thus, conditional on $\mathcal F_{\mathrm{pre}}$, the probability that
BABR returns a certified but invalid policy is at most $\delta$.
Averaging over $\mathcal F_{\mathrm{pre}}$ proves the unconditional
statement in Theorem 3.
\end{proof}

The certification proof treats the frozen routing policy end to end.
Policy-induced filtering of which queries reach downstream models is
therefore already reflected in
$(M_{\mathrm{cert}},K_{\mathrm{cert}})$. The result does not cover an
exogenous distribution shift between certification and deployment.

\subsection{Scope of the Theoretical Results}
\label{sec:supp-theory-diagnostics}

The three theoretical results have different scopes. Theorem 1 is a
structural statement about the fitted Bellman policy under explicit
single-crossing conditions. Theorem 2 is a finite-class population
cost result relative to the explicit comparator in
\eqref{eq:supp-robust-class}. Theorem 3 is the deployment-validity
result and is independent of the structural assumptions and fitted
model correctness.

Theorem 2 does not claim completeness of the shadow-price sweep. In
particular, it does not bound the gap between
$\Pi_{\mathrm{BABR}}$, the continuous family
$\{\pi_{\mu,\nu}:\mu,\nu\geq0\}$, the unrestricted deterministic
path-legal policy class, or its randomized convexification. These are
representation gaps, whereas Theorem 2 controls only finite-sample
selection error inside the frozen generated class.



\section{Model Outputs and Cost Ledgers}
\label{sec:supp-cost-ledgers}

This section provides the output-generation details, full single-model
accuracies, cost construction, and accounting conventions omitted from
the main paper. All methods and both routing topologies use the same
frozen output pools and benchmark-specific cost ledgers.

\subsection{Output Pools and Model Statistics}
\label{sec:supp-outputs}

\paragraph{MMLU.}
The final MMLU analysis pool contains $13{,}936$ questions after
deduplication and restriction to items with a complete valid
four-model cache. For each local model, an item is evaluated under four
option-order rotations. The logits of the anchored option letters are
mapped back to the original choices and combined into one option
distribution; the predicted option and its probability are retained.
No answer tokens are decoded. GPT-5.4 is queried once per item with
reasoning enabled and returns an option letter together with a
verbalized confidence.

\paragraph{HotpotQA.}
We uniformly sample $14{,}000$ unfiltered examples from the HotpotQA
training split. Local models generate free-form answers greedily with
\texttt{do\_sample=False}, \texttt{num\_beams=1}, and
\texttt{max\_new\_tokens=64}. GPT-5.4 returns a free-form answer and a
verbalized confidence in the same call.

Correctness is exact option-letter match on MMLU and exact match after
the official HotpotQA answer normalization. For local models, the raw
confidence is the predicted-option probability on MMLU and the
geometric mean of the generated-token probabilities on HotpotQA. For
GPT-5.4, it is the elicited verbalized confidence. These are raw
post-call signals rather than assumed error probabilities; BABR fits
and calibrates its commit-risk estimators separately on
$D_{\mathrm{fit}}$.

Each query--model pair is evaluated exactly once and cached. Every
method, topology, operating point, and split seed reads the same
answer, confidence, and correctness record. Thus, differences between
methods arise from routing decisions rather than regeneration
variance. Table~\ref{tab:supp-model-accuracy} reports the resulting single-model
performance on the two complete cached analysis pools.

\begin{table}[t]
\centering
\small
\setlength{\tabcolsep}{5pt}
\begin{tabular}{@{}l rr@{}}
\toprule
Model
& MMLU Acc. (\%)
& HotpotQA EM (\%) \\
\midrule
Llama-3.2-3B  & 62.27 & 62.24 \\
Qwen3-14B     & 77.60 & 73.99 \\
Llama-3.3-70B & 81.94 & 76.29 \\
GPT-5.4       & 92.87 & 82.76 \\
\bottomrule
\end{tabular}
\caption{
Single-model performance on the complete cached analysis pools.
MMLU accuracy uses exact option-letter match; HotpotQA uses normalized
exact match.
}
\label{tab:supp-model-accuracy}
\end{table}

\subsection{Cost Construction and Normalized Ledgers}
\label{sec:supp-ledgers}

All local models use the same 4-bit quantized configurations used to
produce the frozen cache and are profiled on the four-GPU NVIDIA A10
node described in the main paper. For each model and benchmark, we
measure $200$ calls through the same prompt-construction and inference
code path used for cache generation. Local cost is measured in
aggregate GPU-seconds, namely wall-clock time multiplied by the
number of occupied GPUs.

GPT-5.4 is token-priced. Using the price snapshot fixed for the
experiments, the input and output rates are
$r_{\mathrm{in}}=\$2.50$ and
$r_{\mathrm{out}}=\$15.00$ per million tokens, respectively; billed
output includes reasoning tokens. The mean GPT-5.4 input/output counts
are $139.0/55.3$ tokens on MMLU and $1{,}463.2/56.5$ on HotpotQA.
Writing $\bar t_{\mathrm{in}}$ and $\bar t_{\mathrm{out}}$ for these
means, the dollar cost per call is
\[
d_{\mathrm{GPT}}
=
\frac{
r_{\mathrm{in}}\bar t_{\mathrm{in}}
+
r_{\mathrm{out}}\bar t_{\mathrm{out}}
}{10^6}.
\]
We convert this amount to A10-equivalent aggregate GPU-seconds using
the fixed rate
$r_{\mathrm{A10}}=\$0.203$ per A10 GPU-hour:
\[
g_{\mathrm{GPT}}
=
\frac{3600\,d_{\mathrm{GPT}}}{r_{\mathrm{A10}}}.
\]
This gives one common compute-equivalent unit for local and hosted
calls. Table~\ref{tab:supp-cost-ledgers} summarizes the measured
A10-equivalent per-call costs and the normalized values used in the
routing experiments.

\begin{table}[t]
\centering
\small
\setlength{\tabcolsep}{4pt}
\begin{tabular}{@{}l rr rr@{}}
\toprule
& \multicolumn{2}{c}{MMLU}
& \multicolumn{2}{c}{HotpotQA} \\
\cmidrule(lr){2-3}\cmidrule(l){4-5}
Model
& Eq. GPU-s
& Norm.
& Eq. GPU-s
& Norm. \\
\midrule
Llama-3.2-3B  &  0.583 &  1.0 &  1.015 &  1.0 \\
Qwen3-14B     &  2.802 &  4.8 &  4.383 &  4.3 \\
Llama-3.3-70B & 14.595 & 25.0 & 15.921 & 15.7 \\
GPT-5.4       & 20.93  & 36.0 & 79.98  & 78.7 \\
\bottomrule
\end{tabular}
\caption{
Measured A10-equivalent cost per call and the normalized ledgers used
in all experiments. Local entries are measured aggregate GPU-seconds;
GPT-5.4 entries convert token charges to the same unit. Raw quantities
are rounded for display, whereas the normalized values are the locked
benchmark-specific costs used by the routing code.
}
\label{tab:supp-cost-ledgers}
\end{table}

The corresponding fixed normalized ledgers are
\begin{equation}
\begin{aligned}
\text{MMLU:}\quad
&(c_{3\mathrm B},c_{14\mathrm B},c_{70\mathrm B},c_{\mathrm{GPT}})
=(1,4.8,25,36),\\
\text{HotpotQA:}\quad
&(c_{3\mathrm B},c_{14\mathrm B},c_{70\mathrm B},c_{\mathrm{GPT}})
=(1,4.3,15.7,78.7).
\end{aligned}
\label{eq:supp-cost-ledgers}
\end{equation}
The same ledger is used by every method and both topologies on a given
benchmark. Human deferral is parameterized relative to the terminal
model:
\[
h=m\,c_{\mathrm{GPT}},
\qquad
m\in
\{0.1,0.25,0.5,0.75,1,1.5,2,10\}.
\]
Thus \(h\) represents a deployment scenario rather than a claimed
universal monetary cost of human review.

\subsection{Cost-Accounting Conventions}
\label{sec:supp-accounting}

A trajectory is charged for every model it actually invokes, including
the initial model, and additionally incurs $h$ if it terminates in
human deferral. The cost of an already observed model is retained in
the cumulative trajectory ledger but is not charged again when the
post-call router commits, invokes a successor, or defers.

Offline fitting, boundary search, policy construction, admission,
selection, and certification are excluded from deployment trajectory
cost for every method. Non-LLM router-side inference is also excluded
uniformly.
Any additional answer-generating model invocation would be charged as
another model call; cached confidence or score extraction from an
already incurred call adds no model-call cost.

Because all methods operate on the same frozen cache, routing a query
to a given model always exposes the same answer and correctness label.
The shared-cache convention isolates the cost and reliability effects
of the routing policy itself and prevents model-sampling variability
from entering paired comparisons.
\section{Implementation Details}
\label{sec:supp-implementation}

This section records implementation choices not specified in the main
paper. The boundary-search schedule, confidence-budget allocation, and
selection and certification edge cases are defined in
Sections~\ref{sec:supp-generator}--\ref{sec:supp-edge-cases}.

\subsection{Primary Data Splits and Random Seeds}
\label{sec:supp-splits-implementation}

For each dataset and seed $s\in\{0,\ldots,19\}$, stable question keys
are shuffled with \texttt{numpy.random.default\_rng(s)} and then sliced
in the order
\[
|D_{\mathrm{fit}}|=3{,}000,\qquad
|D_{\mathrm{opt}}|=3{,}000,\qquad
|D_{\mathrm{cert}}|=6{,}000,
\]
with all remaining examples assigned to $D_{\mathrm{test}}$. Thus
$|D_{\mathrm{test}}|=1{,}936$ on MMLU and $2{,}000$ on HotpotQA. The
implementation asserts that the four subsets are pairwise disjoint and
exhaust the analysis pool. All $192$ operating points for a fixed seed
share this partition, so the split seed, rather than an operating-point
cell, is the unit of inference.

MMLU question keys are the first $16$ hexadecimal characters of a
SHA-256 digest of the question and answer choices. HotpotQA keys use the
question and source-example identifier. These stable keys are used for
all cache joins and split manifests.

\subsection{Path-Legal Feature Sets}
\label{sec:supp-features}

Feature matrices are constructed from a positive whitelist. At a state
corresponding to an invoked-model path, the router may use static query
features, output features of models already invoked on that path, and
pairwise features whose two model outputs have both been observed.
Table~\ref{tab:supp-features} lists the feature families.

\begin{table*}[t]
\centering
\small
\setlength{\tabcolsep}{5pt}
\begin{tabular}{@{}p{0.17\textwidth}p{0.36\textwidth}p{0.36\textwidth}@{}}
\toprule
Feature group & MMLU & HotpotQA \\
\midrule
Static query
& Question length
& Question length and a binary comparison-type indicator \\
Local model output
& Confidence, $1-$confidence, four-option entropy, and top-two option margin
& Confidence, $1-$confidence, maximum token entropy over the generated answer, and minimum top-two token margin over the answer \\
GPT-5.4 output
& Confidence and $1-$confidence
& Confidence and $1-$confidence \\
Pairwise output
& Exact agreement between predicted option letters
& Agreement after official answer normalization and official token F1 between the two answers \\
\bottomrule
\end{tabular}
\caption{Path-legal feature families. A model-output feature is included
only after the corresponding model has been invoked, and a pairwise
feature is included only after both outputs have been observed.}
\label{tab:supp-features}
\end{table*}

For the local tiers, confidence is the cached predicted-option
probability on MMLU and the geometric mean generated-token probability
on HotpotQA. GPT-5.4 exposes no token distribution, so entropy and
margin are unavailable for that tier. The HotpotQA comparison-type flag
is treated as static query metadata; the annotator difficulty field is
excluded. Raw question text is not used by these tabular estimators.

The entry state has $5$ features on MMLU and $6$ on HotpotQA. The
full-path state
$(3\mathrm{B},14\mathrm{B},70\mathrm{B},\mathrm{GPT})$ has $21$ and
$28$ features, respectively. There are $4$ reachable path states in the
fixed chain and $8$ in the skip-connected DAG. The same state feature
vector is supplied to the commit-risk model and to every continuation
regressor leaving that state.

Gold answers, per-model correctness or wrongness, exact-match labels,
question keys, and outputs of uncalled models are excluded from every
feature matrix. Raw answer strings and option identities are not passed
directly to the estimators; they contribute only through the listed
agreement and F1 summaries after both outputs are available. Downstream
outputs may serve as fitting targets but never as deployment-time
features before invocation.

\subsection{Commit-Risk Estimation}
\label{sec:supp-risk-estimation}

BABR fits one commit-risk predictor for each reachable state. Its target
is the wrongness indicator of the current model, which is the last model
on the corresponding path. The first stage is L2-regularized logistic
regression. The inverse regularization strength is selected separately
at each state by five-fold cross-validation over
\[
C\in\{0.01,0.1,1,10\},
\]
using mean log loss. The folds are shuffled with fixed random state
$0$, and the solver iteration limit is $2{,}000$. The selected logistic
model is refitted on the available fitting rows, after which isotonic
regression is fitted to its scores with out-of-range predictions
clipped. Final probabilities are clipped to
$[10^{-6},1-10^{-6}]$. If the wrongness target is constant, BABR uses
the clipped empirical constant and fits no classifier.

The commit-risk model is independent of $(\mu,\nu)$ and of
$(\alpha,\kappa,h)$. Within each fitting phase it is therefore fitted
once per dataset, topology, seed, and reachable state and reused across
all price pairs and operating points. The estimator class and
hyperparameters are identical across datasets; only the legal feature
columns differ.

\subsection{Continuation-Value Estimation}
\label{sec:supp-continuation-estimation}

For every reachable state and legal successor, BABR fits one
continuation regressor. The estimator standardizes the current-state
features and applies Ridge regression with fixed L2 penalty $1.0$. Its
inputs contain no feature of the successor or any later model. The
target is the fitted value of the successor state on the same fitting
rows, which has already been constructed at a later vertex in reverse
topological order.

Unlike the commit-risk target, the successor-state value depends on the
shadow-price pair. Consequently, every continuation regressor is
refitted for every queried or retained price pair. The same estimator
and penalty are used on both datasets.

\subsection{Boundary Search and Full Refit}
\label{sec:supp-boundary-refit}

Boundary generation deterministically divides $D_{\mathrm{fit}}$ into
$1{,}500$ provisional-training and $1{,}500$ internal-holdout examples.
The row indices are shuffled with
\texttt{numpy.random.default\_rng(1000*s+7)}, where $s$ is the primary
split seed. Provisional risk and continuation models are fitted on the
first half, while the second half supplies the risk, coverage, and cost
statistics used by the boundary search. Neither $D_{\mathrm{opt}}$ nor
$D_{\mathrm{cert}}$ is accessed during this phase.

After the retained normalized price set is frozen, all provisional
policies are discarded. BABR refits the price-independent commit-risk
models and every price-dependent continuation model on all of
$D_{\mathrm{fit}}$, producing one complete deterministic Bellman policy
per retained price pair. The exact ladder, bracketing, warm-start,
guard-probe, and canonicalization rules are given in
Section~\ref{sec:supp-generator} and Algorithms~S1--S2.

\subsection{Numerical Selection and Certification Conventions}
\label{sec:supp-numerical-conventions}

Selection and certification use the rules in
Sections~\ref{sec:supp-confidence-allocation} and
\ref{sec:supp-edge-cases}. For integer counts $0\leq k\leq m\leq n$, the one-sided
Clopper--Pearson bounds are implemented as exact Beta quantiles:
\begin{align*}
U_{\mathrm{CP}}(k,m;d)
&=
\begin{cases}
1, & k=m,\\
F^{-1}_{\mathrm{Beta}(k+1,m-k)}(1-d), & k<m,
\end{cases}\\
L_{\mathrm{CP}}(m,n;d)
&=
\begin{cases}
0, & m=0,\\
F^{-1}_{\mathrm{Beta}(m,n-m+1)}(d), & m>0.
\end{cases}
\end{align*}
Here, $F^{-1}_{\mathrm{Beta}(a,b)}(q)$ denotes the
$q$-quantile of a $\mathrm{Beta}(a,b)$ distribution. A candidate with no automated responses on $D_{\mathrm{opt}}$ is not
admitted. If no candidate is admitted, BABR returns
\textsc{No Candidate} without opening $D_{\mathrm{cert}}$. A selected
policy with no automated responses on $D_{\mathrm{cert}}$ returns
\textsc{No Certificate}.

Exact action-value ties use the deterministic priority rule in
Section~\ref{sec:supp-tie-breaking}. Exact policy-level cost ties on
$D_{\mathrm{opt}}$ are resolved by the lexicographically smallest
normalized price pair.

\subsection{Software, Hardware, and Reproducibility}
\label{sec:supp-reproducibility}

The routing experiments use Python 3.10.18, NumPy 2.2.6, SciPy 1.15.3,
scikit-learn 1.7.1, pandas 2.3.1, and PyArrow 23.0.0. Policy fitting,
routing, and analysis run on one AMD EPYC 7543 CPU node with $64$ cores
and $250$\,GB RAM. These stages require no GPU because they read the
frozen model-output cache. Local-model outputs were generated on four NVIDIA A10 GPUs;
GPT-5.4 outputs were obtained through the API.

Within the routing pipeline the stochastic components are three. The primary
split uses seed $s\in\{0,\ldots,19\}$, and the internal boundary split uses
$1000s+7$, an arbitrary injective offset of $s$ chosen only so that it cannot
coincide with a primary split seed. The five-fold cross-validation that selects
the logistic regularization strength uses a fold assignment fixed at random
state $0$. Conditional
on the cached outputs and these seeds, the logistic, isotonic, Ridge,
selection, and certification procedures are deterministic. Local
free-form decoding is greedy. Each query--model pair is generated once
and shared by every method, topology, seed, and operating point.


\section{Baseline Implementation Details}
\label{sec:supp-baselines}

This section specifies the finite policy families used for the
certified baseline comparisons. Published methods retain their released
score or routing mechanism and are fitted using $D_{\mathrm{fit}}$. Here, retaining a method means retaining its native score or routing
mechanism; any cache-compatible signal substitution or finite
cost/abstention mapping needed to instantiate that mechanism in the
shared deployment setting is stated explicitly below.
Where a native method requires an online signal outside the common
frozen-output budget, the cache-compatible stagewise signal used here is
stated below. Each finite candidate family is evaluated under the common
$D_{\mathrm{opt}}$ admission and minimum-cost selection rule, followed
by one-shot certification on $D_{\mathrm{cert}}$. Single-policy
references bypass selection and are submitted directly to the final
certificate; $D_{\mathrm{test}}$ is report-only.

\subsection{Shared Certified-Adaptation Protocol}
\label{sec:supp-baseline-wrapper}


All methods use the same split assignments, cached model outputs,
benchmark-specific cost ledger, human cost $h$, and trajectory-cost
accounting. Each method is evaluated under its prespecified candidate-generation
rule. For target-independent families, the resulting action traces are
identical across operating conditions and are therefore cached and
reused, while admission and selection are performed separately for
every $(\alpha,\kappa,h)$. Target-dependent families, including BABR
and its Bellman ablations, are recomputed for each condition. Trace
reuse is solely a computational shortcut and does not change any
method's candidate family, data access, or outer certification
protocol. For large
candidate lattices, policies with identical action vectors on
$D_{\mathrm{opt}}$ are collapsed to a canonical representative before
admission. Within each identical-action group, the lexicographically smallest
threshold tuple is retained. This computational deduplication is used for CHA, FrugalGPT,
and ECE.

The method-specific paragraphs below define the finite candidate family
supplied to this common outer protocol. Router, encoder, scorer, calibrator, and verifier inference is
excluded from trajectory cost for every method, including BABR; model calls
and human deferral are charged according to
Section~\ref{sec:supp-accounting}.

\subsection{Simple References and Internal Ablations}
\label{sec:supp-simple-baselines}

\paragraph{Confidence cascade.}
The cascade follows the cheapest-successor chain. At each nonterminal
state it commits when the calibrated current-answer risk is below the
stage threshold and otherwise invokes the next model; the terminal state
commits or defers by the same comparison. The thresholds are the
$D_{\mathrm{fit}}$ risk quantiles at levels
$\{0.10,0.30,0.50,0.70,0.90\}$, giving at most $5^4=625$ policies.
This reference shares BABR's calibrated risk models but uses neither
continuation values nor query-dependent skip actions
\citep{jitkrittum2024doesconfidencebasedcascadedeferral}.

\paragraph{Post-hoc deferral.}
At a nonterminal state, a nonrecursive logistic predictor estimates the
event that the current model is wrong and the cheapest legal successor is
correct. The router invokes that successor when the score exceeds a
threshold and otherwise commits. At a terminal state, the target is simply
current-model wrongness and the same threshold decides commit versus
human deferral. The predictor uses only the current state's path-legal
features, with inverse regularization $1.0$ and an iteration cap of
$2000$. The candidate family contains $20$ thresholds evenly spaced on
$[0.02,0.90]$.

\paragraph{Fixed-model references.}
Always-GPT invokes the terminal model and commits for every query. The
analogous always-3B, always-14B, and always-70B policies are evaluated in
the same way. Each is a single frozen policy and is certified directly.

\paragraph{Best static path.}
The skip-DAG comparison includes a preregistered catalogue of five static
portfolio paths:
\[
3\mathrm{B}\!\to\!\mathrm{GPT},\quad
3\mathrm{B}\!\to\!14\mathrm{B}\!\to\!\mathrm{GPT},\quad
3\mathrm{B}\!\to\!70\mathrm{B}\!\to\!\mathrm{GPT},
\]
\[
14\mathrm{B}\!\to\!\mathrm{GPT},\qquad
14\mathrm{B}\!\to\!70\mathrm{B}\!\to\!\mathrm{GPT}.
\]
Each path uses the confidence-cascade rule with its own state-specific
risk models and the same five quantile thresholds per stage. The union of
these path-restricted families contains at most $425$ policies. The two 14B-start templates are static portfolio-entry routes rather
than paths rooted at BABR's designated 3B initial node. Their
trajectory cost begins at the selected entry model. This is a
static portfolio reference and is reported only with the skip-connected
setting.

\paragraph{Risk-first cascade.}
This ablation removes continuation values. It follows the cheapest legal
successor, commits when calibrated risk is at most a commit threshold,
defers early when risk is at least a deferral threshold, and otherwise
continues. The commit grid is
$\{0.02,0.05,0.08,0.12,0.18,0.25,0.35,0.50\}$ and the deferral grid is
$\{0.55,0.70,0.85,1.01\}$, where $1.01$ disables early deferral, giving
$32$ policies. This $32$-policy family uses the same confidence-budget allocation,
width-capped Clopper--Pearson admission rule, empirical minimum-cost
selection on $D_{\mathrm{opt}}$, and one-shot
$D_{\mathrm{cert}}$ certification as full BABR. Thus, the ablation
changes the policy-generation rule by removing continuation values
while holding the outer selection and certification protocol fixed. 

\paragraph{Fixed shadow-price catalogue.}
This ablation retains BABR's Bellman recursion but replaces boundary
adaptation by a prespecified $15\times9$ price catalogue. The risk-price
multipliers are
\[
\{0.02,0.05,0.1,0.2,0.5,1,2,4,8,16,32,64,128,256,512\},
\]
and the coverage-price multipliers are
\[
\{0,0.02,0.05,0.1,0.2,0.5,1,2,4\},
\]
for $135$ pairs. Admission, cost selection, and final certification are
unchanged.

\paragraph{No admission buffer.}
This ablation sets $\lambda=0$, so optimization-split admission requires
only the unbuffered risk upper bound and the coverage lower bound. The
boundary search is retargeted to the same unbuffered criterion; all other
components are unchanged.

\subsection{Fixed-Chain Published Baselines}
\label{sec:supp-chain-baselines}

\paragraph{AutoMix.}
We use the released lookup-table policy construction with eight
observation bins, nine observation levels, and the released scalar reward
sweep over $\{0,\ldots,4999\}$. To avoid adding 32 verification samples per routing observation, we
replace AutoMix's native self-verification signal with the current
model's cached confidence. Our study isolates routing under a common
online inference budget; comparing confidence estimators would require
granting all methods comparable additional computation and charging all
extra model calls. A terminal human
threshold is added from
\[
\{0.02,0.05,0.08,0.12,0.18,0.25,0.35,0.5,0.7,1.01\},
\]
where $1.01$ disables deferral. The reported row is therefore a
cache-compatible certified adaptation, not a full reproduction of the
self-verification pipeline. Distinct swept policies combined with the ten
human thresholds yield between $70$ and $150$ candidates across seeds
\citep{aggarwal2024automix}.

\paragraph{Cascaded Human--AI.}
CHA follows the released Bayesian logistic calibration and decision order:
uncertainty-based abstention is tested first, followed by commitment and
then escalation. The posterior mean is used as the deferral score and the
posterior standard deviation as the abstention score. We retain the
released feature transform, missing-value convention, priors, and sampling
defaults. Under the shared frozen-output budget, each tier's cached confidence
is used as the stagewise verification signal; the released Bayesian
calibration and decision order are otherwise retained. Seven stagewise thresholds are drawn from the same
five $D_{\mathrm{fit}}$ quantile levels; the resulting $5^7$ lattice is
collapsed by action vector to approximately $5{,}500$--$6{,}200$
candidates per seed~\citep{fanconi2026cascaded}.

\paragraph{FrugalGPT.}
The released sequence classifier scores the concatenated question and
current answer. Along the fixed model order, a stage commits when its score
strictly exceeds the service threshold and otherwise invokes the next
model. The model order is fixed to the study's chain so that the topology
is held constant. Five $D_{\mathrm{fit}}$ score quantiles are used at each
of the four stages, producing $5^4=625$ candidates. The scorer is trained
with the released configuration; only the common admission, selection,
and certification layer is added \citep{chen2023frugalgpt}.

\paragraph{Reliable Edge--Cloud--Expert routing.}
ECE is implemented from the released implementation
as a fixed edge--cloud--expert chain. Each
automated tier commits when its native confidence exceeds a stage
threshold and otherwise escalates, with human review as the terminal
fallback. Five $D_{\mathrm{fit}}$ confidence quantiles per stage produce
$625$ candidates, reduced to approximately $500$ distinct action vectors.
The paper's system-level misalignment test is not used because it controls a
different reliability functional; the shared selective-risk and
minimum-automation certificate is applied instead. Following the same matched-budget principle, we use native answer
confidence in place of ECE's separately computed epistemic-uncertainty
signal. A full comparison of uncertainty signals would require
comparable additional inference for all methods and lies outside the
present routing-focused scope~\citep{hou2026reliable}. 

CHA, FrugalGPT, and ECE are reported only for the fixed chain. Extending
them to choose among multiple successors would change their native routing
structure rather than merely evaluate it on a different topology.

\subsection{Skip-DAG Published Baselines}
\label{sec:supp-dag-baselines}

\paragraph{AutoMix.}
The same cache-compatible AutoMix construction is also evaluated on the
skip-DAG. At each post-call state, the action set contains Accept and one
Route action for every legal successor, each evaluated using that state's
observation model and the successor's normalized call cost.

\paragraph{Common adaptation for one-shot portfolio routers.}
RouterDC, GraphRouter, and RouteLLM produce a query-level score
$s_m(x)$ for each of the four models before any candidate model is called.
For each router, we form a finite cost-aware family
\begin{equation}
 m^*(x;\gamma)
 =
 \arg\max_m\{s_m(x)-\gamma c_m\},
\label{eq:supp-router-cost-family}
\end{equation}
where
$\gamma\in\{0,0.002,0.005,0.01,0.02,0.05,0.1,0.2\}$.
The selected model is then invoked. A post-call abstention rule commits
when that model's calibrated risk is at most
$t\in\{0.02,0.05,0.08,0.12,0.18,0.25,0.35,0.5,0.7,1.01\}$ and otherwise
defers; $t=1.01$ disables deferral. This produces $80$ candidates per
router. The initial model choice remains query-only, while the later
abstention decision uses only the output of the model whose cost has
already been incurred.

\paragraph{RouterDC.}
We reuse the multilingual DeBERTa encoder, learnable model embeddings,
contrastive objectives, and AdamW training from the released
implementation. Per-model binary correctness is the training target.
MMLU uses its $57$ subject labels as query groups; HotpotQA follows the
released unsupervised grouping recipe, with encoder embeddings reduced by
t-SNE and clustered into eight groups. Training and checkpoint selection
use only $D_{\mathrm{fit}}$ \citep{chen2024routerdc}.

\paragraph{GraphRouter.}
The released graph neural network, loss, edge-dropout accumulation, and
checkpoint selection are used without architectural changes. The shipped
configuration uses $1000$ epochs, batch size $32$, train-mask rate $0.5$,
learning rate $3\times10^{-4}$, weight decay $10^{-4}$, model embedding
dimension $8$, edge dimension $3$, and the default cost-first scenario.
Only the model count and dataset-specific task count are changed, and the
paper's split routine is replaced by the study's fixed splits
\citep{feng2025graphrouter}.

\paragraph{RouteLLM.}
We use the released matrix-factorization router, which is the shipped
default. Its training filter drops tied pairwise comparisons; the four
possible correctness outcomes for a model pair map directly to the
released win, loss, and tie handling, so no additional label rule is
introduced. All training uses $D_{\mathrm{fit}}$
\citep{ong2024routellm}.

These three methods are one-shot portfolio selectors and are therefore
reported only in the skip-connected column. They are not interpreted as
sequential cascade policies.

\subsection{Path Legality, Cost Accounting, and Leakage Audits}
\label{sec:supp-baseline-audits}

Methods that reuse the calibrated risk estimator use exactly the
path-legal features and fitting procedure in
Sections~\ref{sec:supp-features} and~\ref{sec:supp-risk-estimation}.
The post-hoc predictor is similarly restricted to the current state.
Methods with native statistics use only information available at their
stated decision time: AutoMix uses the current tier's confidence, CHA
uses a $D_{\mathrm{fit}}$ calibration of current-tier confidence, ECE
uses current-tier confidence, and FrugalGPT scores the question and the
current answer. The one-shot routers choose a model from the query alone;
no candidate-model answer is visible before selection.

All method-specific training, threshold construction, and checkpoint
selection use $D_{\mathrm{fit}}$ only. The certification split is sealed
until one policy has been frozen. Feature-construction assertions exclude
gold labels, correctness indicators, uncalled-model outputs, and the
HotpotQA annotator difficulty field. Every method reads the same cached
answer, confidence, and correctness record for a given query--model pair.

Trajectory cost charges each invoked model once and adds $h$ for human
deferral. Dataset-specific simulators enforce the corresponding MMLU or
HotpotQA ledger. Decision-time scorer, encoder, graph, matrix-factorization,
calibration, and verification computation is excluded uniformly, as stated
in Section~\ref{sec:supp-accounting}. This convention is conservative for
BABR because several published baselines use more expensive routing modules.

\section{Cost-Ratio Counterfactual}
\label{sec:supp-cost-ratio}

\begin{table*}[!t]
\centering
\small
\setlength{\tabcolsep}{4pt}
\begin{tabular}{@{}l r rr r r r r@{}}
\toprule
& $c_{70\mathrm B}/c_{\mathrm{GPT}}$
& \multicolumn{2}{c}{Certification rate (\%)}
& \multicolumn{4}{c}{Skip-DAG cost advantage} \\
\cmidrule(lr){3-4}\cmidrule(l){5-8}
Rung
& Ratio
& Fixed chain
& Skip-DAG
& $\Delta C$
& SE
& DAG cheaper
& Co-cert.\ cells \\
\midrule
\multicolumn{8}{l}{\textit{HotpotQA counterfactual}} \\
Native
& 0.199
& 24.71
& 24.69
& $-0.64\%$
& 0.23
& 14/20
& 944 \\
& 0.350
& 24.66
& 24.64
& $-1.77\%$
& 0.41
& 17/20
& 944 \\
& 0.500
& 24.61
& 24.71
& $-5.58\%$
& 0.56
& 20/20
& 944 \\
MMLU-matched
& 0.694
& 24.32
& 24.35
& $-10.71\%$
& 0.68
& 20/20
& 924 \\
& 0.800
& 24.22
& 24.35
& $-13.64\%$
& 0.81
& 20/20
& 922 \\
& 0.950
& 24.06
& 24.32
& $-16.87\%$
& 0.77
& 20/20
& 914 \\
\midrule
\multicolumn{8}{l}{\textit{MMLU reference under its native ledger}} \\
Native
& 0.694
& 69.51
& 71.54
& $-12.61\%$
& 0.45
& 20/20
& 2,612 \\
\bottomrule
\end{tabular}
\caption{
Cost-ratio counterfactual holding all HotpotQA model outputs fixed and
varying only $c_{70\mathrm B}/c_{\mathrm{GPT}}$. SE is the standard error of $\Delta C$ across the $G=20$ split seeds.
Certification rates are computed over all $3{,}840$ cells per
ratio--topology pair. $\Delta C$ is the seed-balanced estimator in
Eq.~\eqref{eq:cf-estimator}; negative values favor the skip-DAG.
``DAG cheaper'' counts seeds with $\Delta C_g<0$, and
``Co-cert.\ cells'' is the total number of cells entering the paired
cost comparison. The final row is an external reference and is not
part of the HotpotQA intervention.
}
\label{tab:cost-ratio-counterfactual}
\end{table*}

\subsection{Protocol}

Under the native cost ledgers, skip connectivity yields a substantially
larger cost reduction on MMLU than on HotpotQA. Because the benchmarks
also differ in model outputs, accuracy gaps, and confidence signals, a
cross-benchmark comparison cannot isolate the role of the cost ledger.
We therefore perform a within-HotpotQA intervention that changes only
the relative cost of the Llama-3.3-70B model.

\paragraph{Intervention.}
Let
\[
r:=\frac{c_{70\mathrm B}}{c_{\mathrm{GPT}}}.
\]
We hold every cached HotpotQA answer, confidence signal, and
correctness label fixed and replace only
$c_{70\mathrm B}$ by $r\,c_{\mathrm{GPT}}$.
The terminal-model cost remains fixed. Human deferral is parameterized
as $h=m c_{\mathrm{GPT}}$, so the complete human-cost grid also remains
unchanged throughout the intervention. All evaluated ratios satisfy
\[
c_{14\mathrm B}<c_{70\mathrm B}<c_{\mathrm{GPT}},
\]
preserving the model-cost ordering.

The primary data splits, commit-risk predictors, and all prespecified
hyperparameters are held fixed. At every ratio, we rerun all
cost-dependent stages of BABR: provisional boundary generation on the
internal partition of $D_{\mathrm{fit}}$, full-$D_{\mathrm{fit}}$
refitting for every retained price pair, certificate-aware admission
and minimum-cost selection on $D_{\mathrm{opt}}$, and one-shot
certification on $D_{\mathrm{cert}}$. Continuation regressors are
refitted because their Bellman targets depend on the cost ledger.
$D_{\mathrm{test}}$ is used only for reporting, and no component is
retuned for the counterfactual.

\paragraph{Design and estimator.}
We evaluate
\[
r\in\{0.199,0.35,0.50,0.694,0.80,0.95\},
\]
where the first rung is the native HotpotQA ledger and
$r=0.694$ matches the MMLU ratio up to rounding. Each ratio is crossed
with both routing topologies, the full set of $192$ operating points,
and the same $20$ split seeds, yielding $3{,}840$ cells per
ratio--topology pair.

For ratio $r$, let $\mathcal S_g(r)$ be the operating cells of seed
$g$ in which both topologies return a certificate, and let
$\widehat C_{\mathrm{DAG},g,r}(c)$ and
$\widehat C_{\mathrm{chain},g,r}(c)$ be their mean
$D_{\mathrm{test}}$ trajectory costs. We report the same seed-balanced
mean-of-ratios estimator used in the main paper:
\begin{equation}
\begin{aligned}
\Delta C_g(r)
&=
\frac{100}{|\mathcal S_g(r)|}
\sum_{c\in\mathcal S_g(r)}
\frac{
\widehat C_{\mathrm{DAG},g,r}(c)
-
\widehat C_{\mathrm{chain},g,r}(c)
}{
\widehat C_{\mathrm{chain},g,r}(c)
},\\
\Delta C(r)
&=
\frac{1}{G}\sum_{g=1}^{G}\Delta C_g(r),
\qquad G=20.
\end{aligned}
\label{eq:cf-estimator}
\end{equation}
Negative values indicate lower cost under the skip-connected DAG.
Standard errors are computed across the $20$ seed-level summaries.

As an implementation check, the native-ledger rung is an exact no-op
and reproduces the original HotpotQA results cell by cell.

\subsection{Results}

Increasing the 70B-to-GPT cost ratio monotonically strengthens the
advantage of skip connectivity. Under the native HotpotQA ledger, the
two topologies differ by only $0.64\%$ in paired cost. At the
MMLU-matched ratio, the skip-DAG is $10.71\%$ cheaper, approaching the
$12.61\%$ advantage observed on MMLU under its native ledger.
Certification rates change by less than one percentage point across
the sweep, so the growing cost advantage is not explained by a
material contraction of the certified operating region.

The intervention therefore identifies the relative 70B cost as a
substantial contributor to the cross-benchmark topology difference.
The remaining gap between the MMLU-matched HotpotQA result and the
native MMLU result is consistent with the benchmarks' different model
outputs, accuracy ladders, and confidence signals.
\section{Additional Results}
\label{sec:supp-additional-results}

\begin{table*}[!t]
\centering
{\small
\setlength{\tabcolsep}{2.6pt}
\begin{tabular}{@{}l cc ccc rrc cc@{}}
\toprule
& \multicolumn{2}{c}{Pooled paired cost} & \multicolumn{3}{c}{$\Delta C$ (\%)} & \multicolumn{3}{c}{Cells} & \multicolumn{2}{c}{Seed-level test} \\
\cmidrule(lr){2-3}\cmidrule(lr){4-6}\cmidrule(lr){7-9}\cmidrule(l){10-11}
Comparator $b$ & {$C_{\mathrm{BABR}}$} & {$C_b$} &  \shortstack{seed-balanced\\MoR} &  \shortstack{seed-balanced\\RoS} &  \shortstack{pooled\\RoS} & {$n_{\mathrm{co}}$} & \shortstack{BABR\\only} & \shortstack{Comparator\\only} & \shortstack{BABR-cheaper\\seeds} & {$p$} \\
\midrule
\multicolumn{11}{l}{\textit{Skip-connected DAG}} \\
Best fixed path & 22.92 & 31.16 & -33.28 & -26.47 & -26.44 & 2691 & 56 & 191 & {20/20} & {$2^{-19}$} \\
Confidence cascade & 21.91 & 39.42 & -48.83 & -44.47 & -44.42 & 2602 & 145 & 75 & {20/20} & {$2^{-19}$} \\
Post-hoc deferral & 9.69 & 25.81 & -59.66 & -62.15 & -62.46 & 1097 & 1650 & 7 & {20/20} & {$2^{-19}$} \\
AutoMix & 21.95 & 25.92 & -18.18 & -15.34 & -15.32 & 2555 & 192 & 117 & {20/20} & {$2^{-19}$} \\
Always-GPT & 13.89 & 36.00 & -62.00 & -62.00 & -61.41 & 1787 & 960 & 13 & {20/20} & {$2^{-19}$} \\
RouterDC & 21.76 & 27.66 & -20.79 & -21.37 & -21.35 & 2541 & 206 & 107 & {20/20} & {$2^{-19}$} \\
GraphRouter & 8.45 & 43.61 & -43.46 & -80.96 & -80.62 & 296 & 2451 & 0 & {20/20} & {$2^{-19}$} \\
RouteLLM & 21.90 & 29.78 & -27.89 & -26.67 & -26.43 & 2587 & 160 & 143 & {20/20} & {$2^{-19}$} \\
\midrule
\multicolumn{11}{l}{\textit{Fixed chain}} \\
Confidence cascade & 26.54 & 39.40 & -39.01 & -32.76 & -32.64 & 2562 & 107 & 115 & {20/20} & {$2^{-19}$} \\
Post-hoc deferral & 11.41 & 25.78 & -54.04 & -55.56 & -55.73 & 1089 & 1580 & 15 & {20/20} & {$2^{-19}$} \\
AutoMix & 26.36 & 38.62 & -26.85 & -31.43 & -31.74 & 2515 & 154 & 186 & {20/20} & {$2^{-19}$} \\
Always-GPT & 17.04 & 36.00 & -53.43 & -53.43 & -52.66 & 1774 & 895 & 26 & {20/20} & {$2^{-19}$} \\
CHA & 26.09 & 32.03 & -7.72 & -18.77 & -18.55 & 2469 & 200 & 202 & {18/20} & 0.000971 \\
FrugalGPT & 10.48 & 32.62 & -66.92 & -67.51 & -67.86 & 979 & 1690 & 5 & {20/20} & {$2^{-19}$} \\
ECE & 27.18 & 36.59 & -33.81 & -25.60 & -25.73 & 2594 & 75 & 233 & {20/20} & {$2^{-19}$} \\
\bottomrule
\end{tabular}
}
\caption{
Expanded MMLU across-grid comparisons over $3{,}840$ seed-specific
cells per topology. All costs and relative-cost summaries use
comparator-specific co-certified cells. MoR and seed-balanced RoS
weight paired seeds equally, whereas pooled RoS combines all paired
cells before forming the ratio and is recoverable from the unrounded
pooled cost columns. The final columns report exact paired tests for
the primary MoR estimator.
}
\label{tab:supp-across-grid-mmlu}
\end{table*}

\begin{table*}[!t]
\centering
{\small
\setlength{\tabcolsep}{2.6pt}
\begin{tabular}{@{}l cc ccc rrc cc@{}}
\toprule
& \multicolumn{2}{c}{Pooled paired cost} & \multicolumn{3}{c}{$\Delta C$ (\%)} & \multicolumn{3}{c}{Cells} & \multicolumn{2}{c}{Seed-level test} \\
\cmidrule(lr){2-3}\cmidrule(lr){4-6}\cmidrule(lr){7-9}\cmidrule(l){10-11}
Comparator $b$ & {$C_{\mathrm{BABR}}$} & {$C_b$} &  \shortstack{seed-balanced\\MoR} &  \shortstack{seed-balanced\\RoS}  & \shortstack{pooled\\RoS} & {$n_{\mathrm{co}}$} & \shortstack{BABR\\only} & \shortstack{Comparator\\only} & \shortstack{BABR-cheaper\\seeds} & {$p$} \\
\midrule
\multicolumn{11}{l}{\textit{Skip-connected DAG}} \\
Best fixed path & 44.15 & 64.21 & -39.47 & -31.48 & -31.23 & 924 & 24 & 12 & {20/20} & {$2^{-19}$} \\
Confidence cascade & 40.41 & 65.18 & -45.26 & -38.61 & -38.01 & 836 & 112 & 12 & {20/20} & {$2^{-19}$} \\
Post-hoc deferral & 24.52 & 109.06 & -78.43 & -79.09 & -77.51 & 245 & 703 & 3 & {20/20} & {$2^{-19}$} \\
AutoMix & 25.50 & 47.90 & -43.95 & -45.52 & -46.76 & 501 & 447 & 3 & {20/20} & {$2^{-19}$} \\
Always-GPT & 24.03 & 78.74 & -69.53 & -69.53 & -69.48 & 477 & 471 & 3 & {20/20} & {$2^{-19}$} \\
RouterDC & 26.87 & 53.90 & -39.73 & -47.70 & -50.16 & 525 & 423 & 3 & {20/20} & {$2^{-19}$} \\
GraphRouter & {--} & {--} & {N/A} & {N/A} & {N/A} & 0 & 948 & 0 & {--} & {--} \\
RouteLLM & 28.24 & 54.83 & -38.23 & -46.28 & -48.49 & 555 & 393 & 5 & {20/20} & {$2^{-19}$} \\
\midrule
\multicolumn{11}{l}{\textit{Fixed chain}} \\
Confidence cascade & 40.65 & 65.02 & -44.93 & -37.91 & -37.48 & 837 & 112 & 11 & {20/20} & {$2^{-19}$} \\
Post-hoc deferral & 24.97 & 108.37 & -78.19 & -78.59 & -76.96 & 248 & 701 & 0 & {20/20} & {$2^{-19}$} \\
AutoMix & 25.96 & 57.89 & -47.60 & -53.46 & -55.16 & 504 & 445 & 0 & {20/20} & {$2^{-19}$} \\
Always-GPT & 24.51 & 78.74 & -68.87 & -68.87 & -68.87 & 480 & 469 & 0 & {20/20} & {$2^{-19}$} \\
CHA & 30.55 & 60.96 & -35.71 & -50.02 & -49.89 & 608 & 341 & 0 & {20/20} & {$2^{-19}$} \\
FrugalGPT & 24.54 & 106.92 & -78.56 & -76.64 & -77.05 & 339 & 610 & 0 & {18/18} & {$2^{-17}$} \\
ECE & 26.79 & 56.31 & -56.44 & -51.48 & -52.42 & 520 & 429 & 0 & {20/20} & {$2^{-19}$} \\
\bottomrule
\end{tabular}
}
\caption{
Expanded HotpotQA across-grid comparisons using the aggregation and
testing conventions defined above. ``N/A'' indicates that the two
methods co-certify no operating cell.
}
\label{tab:supp-across-grid-hpqa}
\end{table*}

\subsection{Expanded Across-Grid Comparisons}
\label{sec:supp-across-grid}

The main-paper across-grid table reports the primary paired cost
difference and each method's certification rate.
Tables~\ref{tab:supp-across-grid-mmlu}
and~\ref{tab:supp-across-grid-hpqa} expand the paired-cost analysis
with pooled absolute costs, two alternative relative-cost
aggregations, the decomposition of the certification sets, and the
complete seed-level tests. We do not repeat the certification-rate
columns reported in the main paper.

For comparator $b$, let $\mathcal S_{g,b}$ denote the operating cells
of seed $g$ on which both BABR and $b$ certify. Let
\[
\mathcal I_b
:=
\left\{
g:|\mathcal S_{g,b}|>0
\right\},
\qquad
G_b:=|\mathcal I_b|.
\]
The primary seed-balanced mean-of-ratios (MoR) estimator is
\[
\Delta C_b^{\mathrm{MoR}}
=
\frac{1}{G_b}
\sum_{g\in\mathcal I_b}
\frac{100}{|\mathcal S_{g,b}|}
\sum_{c\in\mathcal S_{g,b}}
\frac{
C_{\mathrm{BABR}}(c)-C_b(c)
}{
C_b(c)
}.
\]
Thus, cells are equally weighted within each seed, and seeds with a
nonempty paired set are equally weighted in the final average.

As a cost-weighted sensitivity analysis, we also compute a
ratio-of-sums (RoS) within each seed,
\[
\Delta C_{g,b}^{\mathrm{RoS}}
=
100
\frac{
\sum_{c\in\mathcal S_{g,b}}C_{\mathrm{BABR}}(c)
-
\sum_{c\in\mathcal S_{g,b}}C_b(c)
}{
\sum_{c\in\mathcal S_{g,b}}C_b(c)
},
\]
and report the seed-balanced average
\[
\Delta C_b^{\mathrm{RoS}}
=
\frac{1}{G_b}
\sum_{g\in\mathcal I_b}
\Delta C_{g,b}^{\mathrm{RoS}}.
\]
This estimator gives greater weight to expensive cells within each
seed while retaining equal weight across seeds.

Finally, the pooled ratio-of-sums (RoS) combines all co-certified cells
before forming the ratio:
\[
\Delta C_b^{\mathrm{pool}}
=
100
\frac{
\sum_{g\in\mathcal I_b}
\sum_{c\in\mathcal S_{g,b}}
\left[
C_{\mathrm{BABR}}(c)-C_b(c)
\right]
}{
\sum_{g\in\mathcal I_b}
\sum_{c\in\mathcal S_{g,b}}
C_b(c)
}.
\]
The displayed $C_{\mathrm{BABR}}$ and $C_b$ columns are pooled mean
costs over this same comparator-specific co-certified set, so
\[
\Delta C_b^{\mathrm{pool}}
=
100
\frac{
C_{\mathrm{BABR}}-C_b
}{
C_b
}
\]
when computed from the unrounded values. The printed costs reproduce
this quantity up to display rounding. Unlike the two seed-balanced
estimators, the pooled estimator gives greater weight to seeds with
more co-certified cells or larger baseline expenditures.

Because the paired set is comparator specific,
$C_{\mathrm{BABR}}$ varies across rows and should be compared only
with $C_b$ in the same row, not with BABR costs in other rows.


The cell columns partition the complete grid into co-certified,
BABR-only, and comparator-only cells. ``BABR-cheaper seeds'' reports
the number of seeds whose primary MoR summary is negative. A seed with
no co-certified cell has no paired summary and is omitted from that
comparison; if no co-certified cell exists overall, the paired costs
and tests are reported as ``N/A.'' The reported $p$-values come from
exact two-sided sign-flip tests on the primary MoR seed-level
summaries. For $G_b$ paired seeds, the test enumerates all
$2^{G_b}$ sign assignments, and its smallest attainable two-sided
$p$-value is $2^{-(G_b-1)}$.

All three relative-cost summaries agree in direction for every defined
comparison: BABR is cheaper under the primary MoR, the seed-balanced
RoS, and the pooled RoS. The two RoS variants are generally close,
indicating that unequal weighting across seeds has limited influence
on most comparisons; their largest difference is $2.46$ percentage
points for RouterDC on the HotpotQA DAG. Larger differences can arise
between MoR and either RoS because MoR weights cellwise relative
differences equally, whereas RoS gives greater influence to expensive
cells. The most pronounced example is GraphRouter on MMLU: the primary
MoR is $-43.46\%$, while the seed-balanced and pooled RoS estimates are
$-80.96\%$ and $-80.62\%$, respectively, over only $296$
co-certified cells. This sensitivity reflects the sparse and
cost-heterogeneous paired set, but no conclusion changes sign under any
of the three aggregations.

The certification-set decomposition further supports the main
conclusion. On MMLU, BABR certifies more cells in 10 of the 15
comparator--topology pairs. In the five exceptions, the comparator's
net certification advantage is only $2$--$158$ cells out of $3{,}840$,
or $0.1$--$4.1$ percentage points, while the co-certified region
remains large, containing $2{,}469$--$2{,}691$ cells. BABR is
nevertheless $7.72\%$--$39.01\%$ cheaper under the primary MoR on
those same paired cells. On HotpotQA, BABR has the highest
certification rate under both topologies: BABR-only cells outnumber
comparator-only cells for every comparator, and GraphRouter has no
co-certified cell. Thus, BABR's cost reductions are obtained over
broad overlapping certified regions rather than through a materially
narrower deployment region. Across the complete grid, BABR preserves
a certified operating region comparable to, and often larger than,
those of the baselines.

All defined primary MoR comparisons favor BABR significantly. Among
comparisons with all $20$ paired seeds, BABR is cheaper in every seed
except against CHA on the MMLU fixed chain, where it is cheaper in
$18$ of $20$ seeds. For FrugalGPT on HotpotQA, two seeds contain no
co-certified cell, and BABR is cheaper in all $18$ remaining paired
seeds. GraphRouter on HotpotQA admits no paired cost comparison.

\subsection{Additional Fixed Operating Points}
\label{sec:supp-fixed-points}

To complement the representative operating points in the main paper,
we vary one deployment requirement at a time while retaining the
high-automation target $\kappa=0.70$. For each benchmark, we first
tighten the selective-risk target while keeping
$h=2c_{\mathrm{GPT}}$, and then reduce the human-deferral cost while
retaining the main-paper risk target. Both routing topologies are
evaluated over the same 20 split seeds.

\begin{figure}[t]
\centering
\includegraphics[width=\columnwidth]{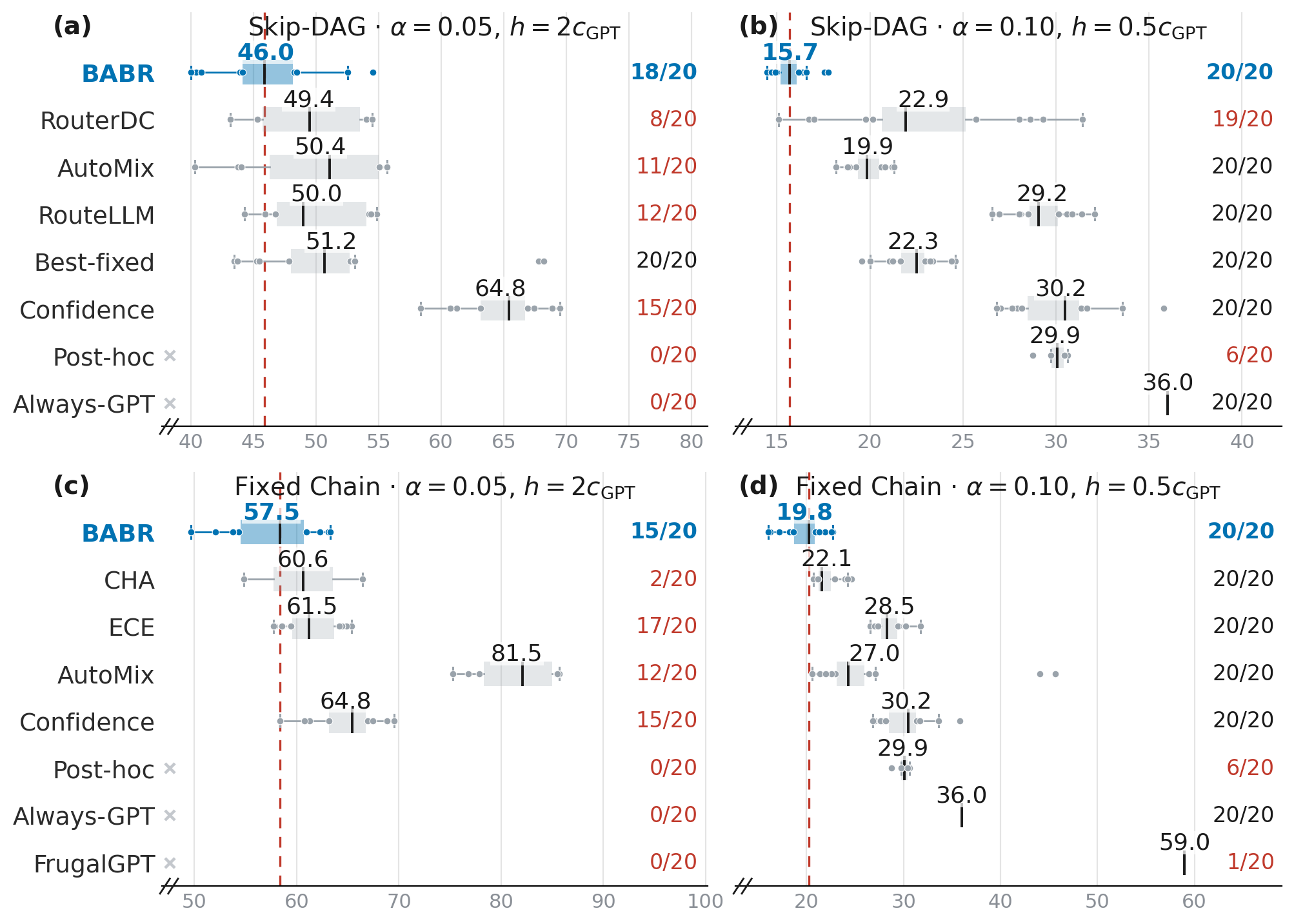}
\caption{
Additional MMLU operating points at $\kappa=0.70$.
Panels (a) and (c) use the stricter target $\alpha=0.05$ with
$h=2c_{\mathrm{GPT}}$; panels (b) and (d) use
$\alpha=0.10$ with the lower human cost
$h=0.5c_{\mathrm{GPT}}$. The top and bottom rows show the
skip-connected DAG and fixed chain, respectively.
}
\label{fig:supp-points-mmlu}
\end{figure}

\begin{figure}[t]
\centering
\includegraphics[width=\columnwidth]{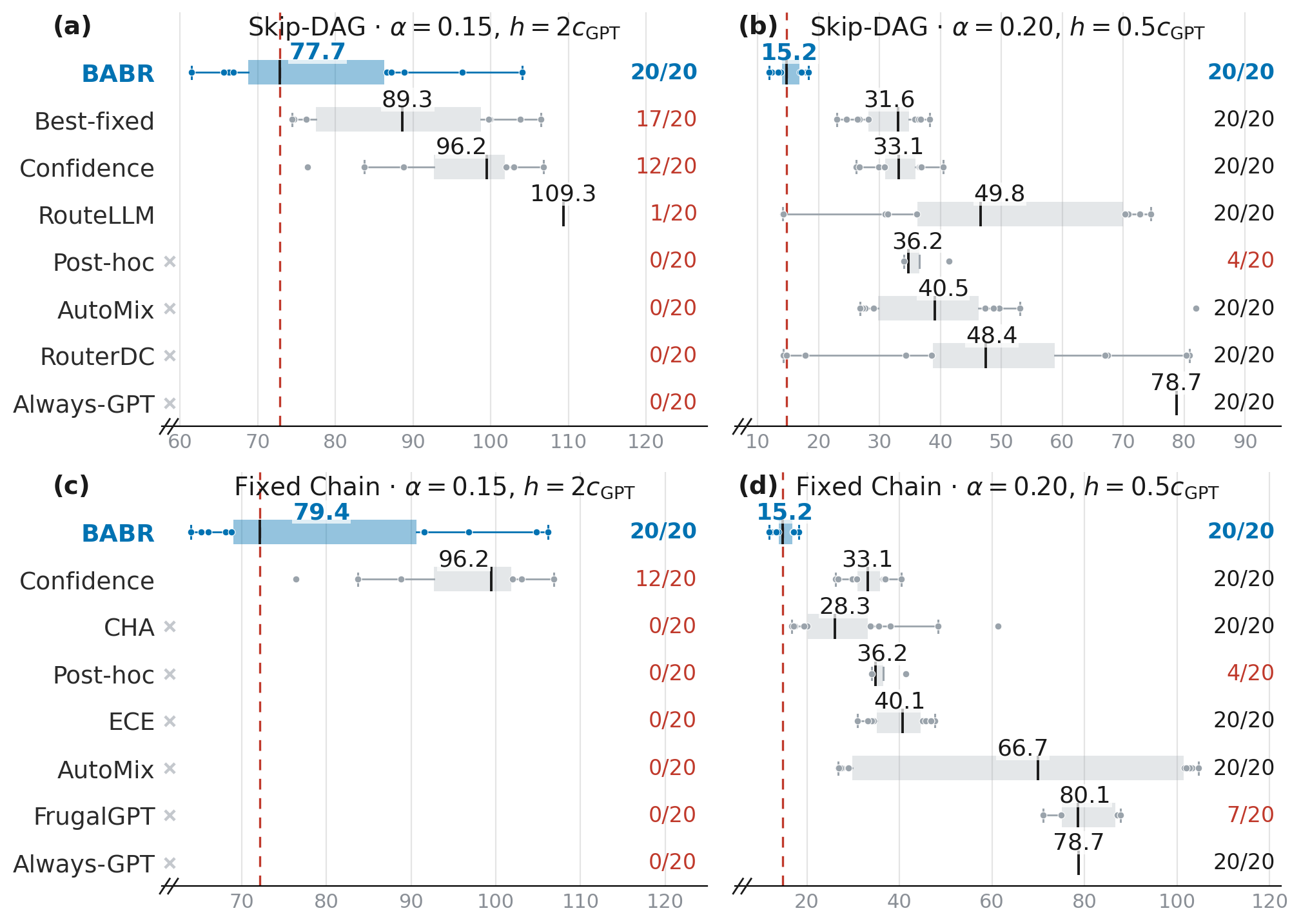}
\caption{
Additional HotpotQA operating points at $\kappa=0.70$.
Panels (a) and (c) use $\alpha=0.15$ with
$h=2c_{\mathrm{GPT}}$; panels (b) and (d) use
$\alpha=0.20$ with the lower human cost
$h=0.5c_{\mathrm{GPT}}$. The top and bottom rows show the
skip-connected DAG and fixed chain, respectively.
}
\label{fig:supp-points-hpqa}
\end{figure}

Figures~\ref{fig:supp-points-mmlu}
and~\ref{fig:supp-points-hpqa} use the same encoding. Boxes summarize
$D_{\mathrm{test}}$ trajectory costs over the seeds for which the
method is certified; numbers above the boxes are means, black bars are
medians, and the dashed vertical line marks the BABR median. The
right-hand labels report certification counts out of 20 seeds. A cross
indicates that the method certifies in no seed and therefore has no
certified-cost distribution.

On MMLU, tightening the risk target to $\alpha=0.05$
substantially reduces certification for several comparators. BABR
certifies in $18/20$ seeds on the skip-connected DAG and $15/20$ on
the fixed chain while attaining the lowest mean certified cost in both
topologies. The best fixed-path reference on the DAG and ECE on the
chain certify slightly more often, but at higher trajectory cost.
Thus, the stricter operating point exposes a trade-off between the
cost of the selected policy and the probability of obtaining a
certificate.

When human review is cheaper, at
$h=0.5c_{\mathrm{GPT}}$, BABR certifies in all 20 seeds under both
topologies and remains the lowest-cost method. Its mean costs are
$15.7$ on the skip-connected DAG and $19.8$ on the fixed chain,
compared with $19.9$ for the closest DAG comparator and above $21$ for
the closest chain comparator. The advantage therefore persists when
early human deferral is relatively inexpensive and is not driven only
by settings in which human review is costly.

HotpotQA exhibits a sharper certifiability boundary. At
$\alpha=0.15$ and $h=2c_{\mathrm{GPT}}$, BABR certifies in all 20
seeds under both topologies, whereas most comparators certify rarely or
not at all. BABR also has the lowest mean certified costs, $77.7$ on
the DAG and $79.4$ on the chain. At the looser main-paper risk target
with lower human cost, many more methods certify, but BABR remains
substantially cheaper, with mean cost $15.2$ under both topologies.

At $\kappa=0.70$, no evaluated method certifies on HotpotQA for
$\alpha\leq0.10$, so those operating points do not admit a
certified-cost comparison. Together, the additional fixed points show
that BABR's cost advantage persists under both tighter reliability
requirements and lower human-deferral costs, while also illustrating
the loss of certification power near the feasible boundary.

\begin{table*}[!t]
\centering
\small
{%
\setlength{\tabcolsep}{4pt}
\renewcommand{\arraystretch}{1.12}
\setlength{\aboverulesep}{0pt}\setlength{\belowrulesep}{0pt}\setlength{\cmidrulesep}{0pt}
\begin{tabular}{l rrrrr !{\vrule width 1pt} rrrrr}
\toprule
\multicolumn{11}{c}{\textbf{Skip-connected DAG}} \\
\midrule
& \multicolumn{5}{c!{\vrule width 1pt}}{MMLU \ (BABR certifies 71.5\%)} & \multicolumn{5}{c}{HotpotQA \ (BABR certifies 24.7\%)} \\
\cmidrule(lr){2-6}\cmidrule(l){7-11}
Ablation & $C_{\mathrm{BABR}}$ & $C_{\mathrm{abl}}$ & $\Delta C$ & Cert. & $\Delta\mathrm{Cert.}$ & $C_{\mathrm{BABR}}$ & $C_{\mathrm{abl}}$ & $\Delta C$ & Cert. & $\Delta\mathrm{Cert.}$ \\
\midrule
Fixed shadow-price catalogue & 25.6 & 28.9 & $-15.4^{\ast}$ & $71.1$ & $+0.4$ & 45.1 & 51.2 & $-13.0^{\ast}$ & $24.9$ & $-0.3$ \\
Risk-first control & 17.6 & 32.5 & $-43.8^{\ast}$ & $58.3$ & $+13.2^{\ast}$ & 39.9 & 60.7 & $-29.8^{\ast}$ & $21.2$ & $+3.4^{\ast}$ \\
Unbuffered admission ($\lambda=0$) & 24.2 & 18.8 & $+23.0^{\ast}$ & $52.7$ & $+18.8^{\ast}$ & 49.6 & 31.2 & $+60.4^{\ast}$ & $16.0$ & $+8.6^{\ast}$ \\
\midrule[1pt]
\multicolumn{11}{c}{\textbf{Fixed chain}} \\
\midrule
& \multicolumn{5}{c!{\vrule width 1pt}}{MMLU \ (BABR certifies 69.5\%)} & \multicolumn{5}{c}{HotpotQA \ (BABR certifies 24.7\%)} \\
\cmidrule(lr){2-6}\cmidrule(l){7-11}
Ablation & $C_{\mathrm{BABR}}$ & $C_{\mathrm{abl}}$ & $\Delta C$ & Cert. & $\Delta\mathrm{Cert.}$ & $C_{\mathrm{BABR}}$ & $C_{\mathrm{abl}}$ & $\Delta C$ & Cert. & $\Delta\mathrm{Cert.}$ \\
\midrule
Fixed shadow-price catalogue & 27.6 & 31.2 & $-14.6^{\ast}$ & $69.5$ & $+0.0$ & 45.4 & 51.5 & $-12.9^{\ast}$ & $24.8$ & $-0.1$ \\
Risk-first control & 21.4 & 32.7 & $-35.2^{\ast}$ & $58.3$ & $+11.2^{\ast}$ & 40.2 & 60.5 & $-29.5^{\ast}$ & $21.2$ & $+3.5^{\ast}$ \\
Unbuffered admission ($\lambda=0$) & 29.8 & 23.1 & $+26.3^{\ast}$ & $48.2$ & $+21.4^{\ast}$ & 50.7 & 32.2 & $+60.6^{\ast}$ & $15.7$ & $+9.0^{\ast}$ \\
\bottomrule
\end{tabular}
}
\caption{
Complete ablations over the locked grid of $3{,}840$ cells per
dataset--topology setting. The two cost columns report mean
trajectory costs on the row-specific co-certified cells.
$\Delta C$ is the seed-balanced average of cellwise percentage
differences, \textbf{not the percentage difference between the two displayed
mean costs}. Negative values favor BABR. Cert.\ is the ablated method's
certification rate over all cells, and
$\Delta\mathrm{Cert.}$ is the full-BABR rate minus the ablated rate
in percentage points; positive values favor BABR. Differences are
computed before rounding. $^{\ast}$ denotes $p<0.05$ under an exact
two-sided sign-flip test on the available seed-level summaries.
}
\label{tab:supp-ablation}
\end{table*}

\begin{figure}[!t]
\centering
\includegraphics[width=0.95\columnwidth]{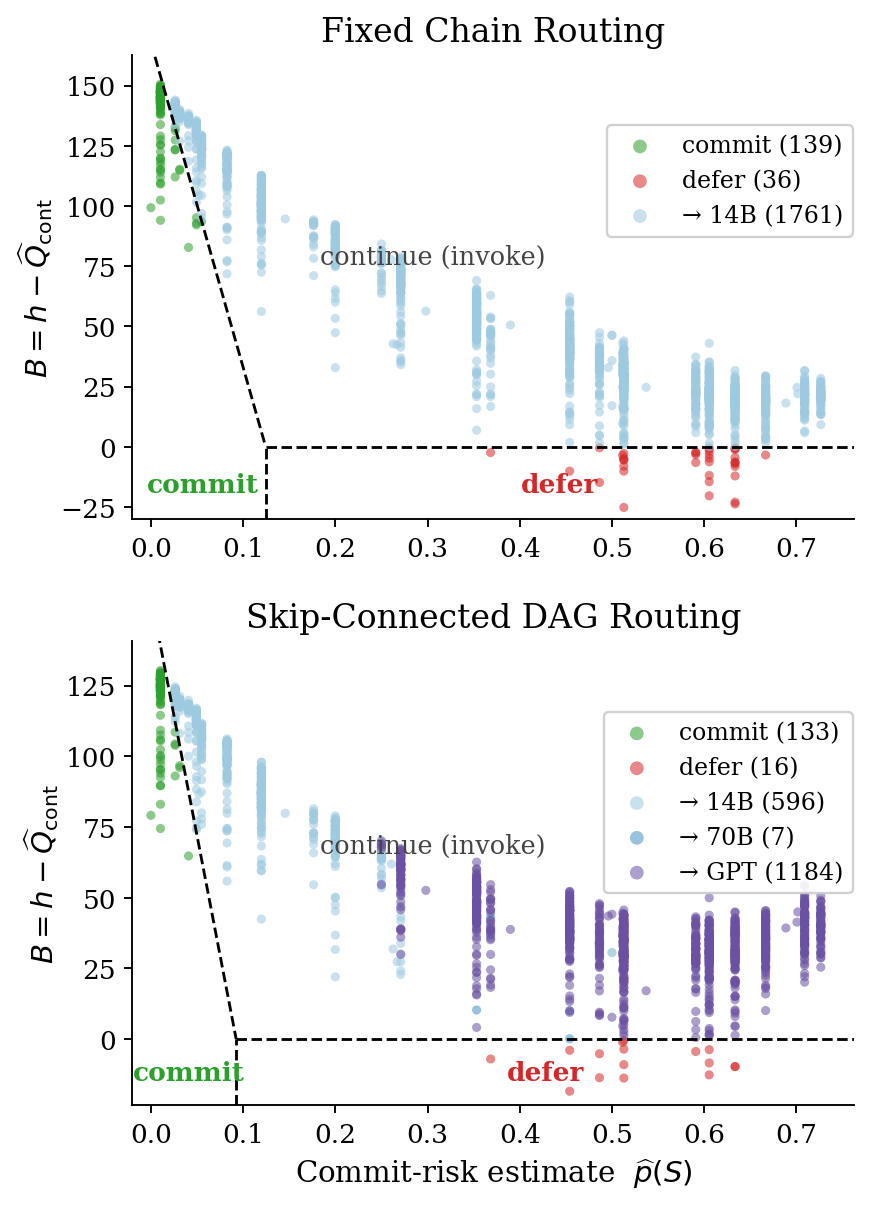}
\caption{
Start-state action partitions for certified fixed-chain (top) and
skip-connected DAG (bottom) policies on the same MMLU
$D_{\mathrm{test}}$ split
($\alpha=0.05$, $\kappa=0.70$, $h=2c_{\mathrm{GPT}}$, seed $0$).
Points are colored by the selected action, and dashed lines mark the
fitted Bellman action-value boundaries.
}
\label{fig:supp-action-region-compare}
\end{figure}

\subsection{Additional Bellman Action-Region Visualizations}
\label{sec:supp-action-region}

The main paper visualizes the start-state action partition of a
certified skip-connected DAG policy. Figure~\ref{fig:supp-action-region-compare}
adds the corresponding fixed-chain policy at the same operating point.
The two panels use the same $1{,}936$ MMLU
$D_{\mathrm{test}}$ queries, cached model outputs, cost ledger, split
seed, and deployment targets; only the set of legal successor edges
differs.

Each query is plotted using its calibrated start-state commit-risk
estimate $\widehat p(S)$ and the continuation-benefit coordinate
\[
\begin{aligned}
B(S)
&=h-\widehat Q_{\mathrm{cont}}(S),\\
\widehat Q_{\mathrm{cont}}(S)
&=
\min_{j\in\operatorname{Succ}(v)}
\widehat Q_{\mathrm{Invoke}(j)}(S).
\end{aligned}
\]
Thus, $B(S)\geq0$ indicates that the best legal continuation has no
greater fitted augmented cost than human deferral. Both panels exhibit
the qualitative commit, continue, and defer partition characterized by
Theorem~1 of the main paper.

The fixed chain has only one legal continuation from the 3B state, so
all $1{,}761$ continued queries invoke Qwen3-14B. In contrast, the
skip-connected DAG partitions the continuation set by successor:
$596$ queries invoke Qwen3-14B, $7$ invoke Llama-3.3-70B, and
$1{,}184$ route directly to GPT-5.4. Thus, the DAG bypasses Qwen3-14B
for $1{,}191$ queries, with the highest-risk continuation states routed
predominantly to GPT-5.4 and the 70B model used only sparsely under this
cost ledger.

The expanded continuation action set also changes the best fitted
continuation value and therefore modestly shifts the terminal-action
counts: the fixed-chain policy commits or defers on $139$ and $36$
queries, respectively, whereas the DAG policy does so on $133$ and
$16$. The resulting mean $D_{\mathrm{test}}$ trajectory cost decreases
from $52.08$ under the fixed chain to $40.44$ under the DAG, a
$22.4\%$ reduction. The comparison therefore illustrates the main
effect of skip connectivity: BABR learns not only whether continuation
is preferable to commitment or human deferral, but also which legal
successor justifies its trajectory cost.

\subsection{Complete Ablation Results}
\label{sec:supp-ablation}

Table~\ref{tab:supp-ablation} reports the complete ablation results
over the locked grid. Paired cost comparisons use row-specific
co-certified cells and the seed-level conventions of
Section~\ref{sec:supp-across-grid}, whereas certification rates use
all $3{,}840$ cells. Consequently, the two absolute cost columns are
comparable only within a row, and $\Delta C$ is not generally equal to
the percentage difference between their displayed means.


The first two ablations isolate the policy-generation components.
Full BABR is $12.9$--$15.4\%$ cheaper than fixed 135-pair shadow-price catalogue, while certification
changes by at most $0.4$ percentage points.
Removing continuation-aware control is more damaging: full BABR is
$29.5$--$43.8\%$ cheaper and certifies
$3.4$--$13.2$ percentage points more cells than the risk-first
variant. These results separate the value of adaptive candidate
placement from the larger benefit of incorporating downstream
continuation values into routing decisions.

The unbuffered row has a different interpretation. Setting
$\lambda=0$ removes the certificate-aware admission buffer from both boundary
targeting and $D_{\mathrm{opt}}$ admission, while leaving the Bellman recursion, empirical minimum-cost objective,
and final certification procedure unchanged.
The resulting variant can select lower-cost policies with less
optimization-split risk slack. Accordingly, the unbuffered variant is
cheaper on co-certified cells, but its certification rate is lower by
$8.6$--$21.4$ percentage points. Across the four settings, it retains
only approximately $64$--$74\%$ of full BABR's certification rate.

The final Clopper--Pearson certification procedure and total
confidence level are the same for the two variants. The difference
therefore concerns the probability of obtaining a certificate rather
than the validity guarantee of a certificate once returned. The
admission buffer favors policies that are more likely to survive
independent certification, at the cost of higher paired trajectory
cost on co-certified cells. This ablation exposes a
cost--certification-success trade-off rather than a uniformly
dominated component.


\end{document}